\pdfoutput=1
\documentclass[letterpaper, 10pt, conference]{ieeeconf}
\IEEEoverridecommandlockouts   %
\usepackage[T1]{fontenc}
\usepackage[utf8]{inputenc}
\usepackage{cite}
\usepackage{amsmath,amssymb,amsfonts}
\usepackage{graphicx}
\usepackage{textcomp}
\usepackage{xcolor}
\usepackage{colortbl}   %
\usepackage{adjustbox}  %
\usepackage{booktabs}
\usepackage{siunitx}
\usepackage{caption}
\usepackage{url}
\usepackage{xurl}
\usepackage{stfloats}   %
\usepackage{placeins}
\usepackage[hidelinks,pdfauthor={},pdftitle={},pdfsubject={},pdfkeywords={}]{hyperref}

\newif\ifdraft
\drafttrue

\newcommand{\dataset}{\textsc{WalkHazard}}
\newcommand{\leadin}[1]{\noindent\textbf{#1}}   %

\title{\LARGE \bf
WalkHazard: A  Benchmark for Sidewalk Hazard Reconstruction \\ from Consumer Phone Captures%
}

\newif\ifanon
\anonfalse

\ifanon
  \author{Anonymous Authors
  }
\else
  \author{Nandi Yang$^{1*}$, Zhizheng Liu$^{1*}$, Liu Liu$^{2}$, and Bolei Zhou$^{1}$%
  \thanks{$^{*}$Equal contribution.}%
  \thanks{$^{1}$University of California, Los Angeles}%
  \thanks{$^{2}$Massachusetts Institute of Technology}%
  }
  \usepackage{eso-pic}
  \usepackage{transparent}
\fi

\IEEEaftertitletext{%
  \vspace{-0.5\baselineskip}
  \begin{center}
  \includegraphics[width=\textwidth]{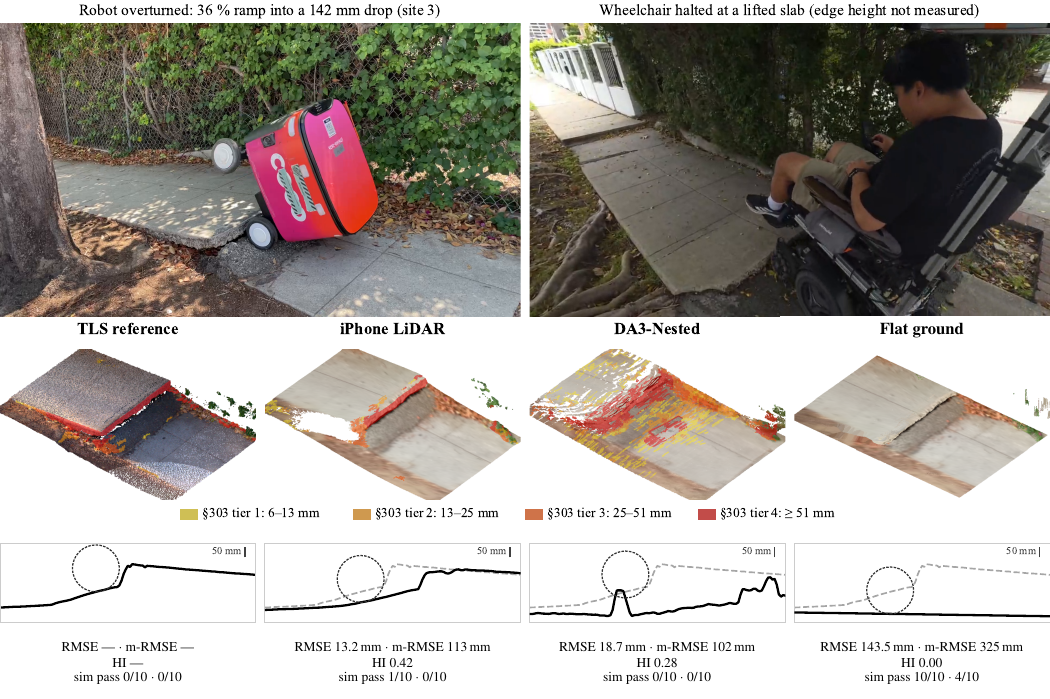}   %
  \captionof{figure}{First row: delivery robot and powered wheelchair failed to pass the sidewalk hazards. Second \& third row: same site, same RGB view with different methods led to different collision surfaces, measured by hazard locations (Sec.~\ref{sec:hazard}). This essentially caused the wheel contacting situation as shown in the section profile, the difference in traversal success rate, and stopping points in the simulation. Flat ground: the collision surface is a plane, shown with the iPhone color for orientation only.}
  \label{fig:teaser}
  \end{center}
  \vspace{0.5\baselineskip}
}

\begin{document}

\maketitle
\thispagestyle{empty}
\pagestyle{empty}

\begin{abstract}
Real-world sidewalks are full of hazards, such as lifted slabs, wide cracks, and broken pavement, which significantly affect the safety and comfort of walking pedestrians as well as micromobility vehicles including delivery robots and powered wheelchairs. Reconstructing and measuring these hazards is crucial for urban infrastructure inspection, accessibility compliance, and stress testing sidewalk robots in simulation. Survey-grade laser scanning can provide accurate reconstruction, but it is slow to deploy and process. Consumer phone captures offer a more accessible alternative, yet existing 3D reconstruction benchmarks average error over the whole scene without scoring the hazards. We introduce \dataset{}, a benchmark for sidewalk hazard reconstruction, consisting of twelve Los Angeles sites with 17 hazard spots, each scanned with a multi-station terrestrial laser scanner to provide ground truth. We capture the same spots using an iPhone and evaluate twelve reconstruction methods. We further propose a Hazard Index that scores whether a reconstruction recovers the hazards without false alarms, and a Traversal Success Rate that measures how a delivery robot fares on each reconstruction in simulation. Our findings show that current models lack consistent metric scale and accurate camera poses on sidewalks; with the phone's LiDAR scale and ARKit poses, the best multi-view models match the phone's LiDAR with fewer false alarms. However, even the best methods still find only about half of the laser-measured hazards, and geometry scores do not predict the robot's outcome at a given spot. Code and data will be released for future research.
\end{abstract}

\section{Introduction}

Sidewalk hazards, such as lifted slabs, wide cracks, and broken pavement, determine the safety and comfort of walking pedestrians and micromobility machines. 
 As shown in Fig.~\ref{fig:teaser}, a commercial delivery robot overturned on a \SI{36}{\percent} (\ang{20}) ramp into a \SI{142}{\milli\meter} drop, and a wheelchair user was halted at a slab edge of similar height. 
Reconstructing these hazards with centimeter-scale accuracy is thus crucial for many downstream applications. Cities audit sidewalks against accessibility standards that set a tripping hazard at a quarter-inch vertical change~\cite{ada2010}, and carry repair backlogs measured in billions of dollars~\cite{willits2015,nyc2019,seattle2025}. Sidewalk robots are trained and evaluated in reconstructed digital twins~\cite{vid2sim,metaurban,sidewalkbench}, and the sidewalk terrain determines whether a robot can pass.

To obtain a centimeter-scale reconstruction of the sidewalk hazards, existing approaches usually require a laborious setup. Terrestrial laser scanning (TLS) resolves centimeter faults with a millimeter error floor, but each site requires a dedicated deployment: a stationary instrument costing fifty times a consumer phone~\cite{leicapricing}, set up at several stations per site and registered afterward with time-consuming post-processing. Such instruments do not scale to the sidewalk mileage a city maintains or a delivery fleet traverses, and hence the hazard geometry of most sidewalks is either judged by eye at repair time~\cite{sfapc} or never measured at all.

Consumer phone captures provide a more accessible and convenient alternative for sidewalk hazard reconstruction. Recent visual geometry foundation models can recover metric or near-metric depth and camera poses from the phone camera alone~\cite{moge3,depthpro,da3,mapanything,vggt,vggtomega,pi3,pi4,vipe}.
Many phones also have LiDARs and other sensors to help recover the metric scale.
However, it is unclear whether current models are accurate enough at centimeter-scale hazard reconstruction, as existing 3D reconstruction benchmarks focus on indoor environments~\cite{nyuv2,scannet,scannetpp}, outdoor buildings~\cite{eth3d,tanksandtemples}, and driving scenes~\cite{kitti}.
In addition, existing evaluations score the overall reconstruction accuracy~\cite{e3dbench,spatialbench,da3} rather than the hazards themselves and hence do not reflect whether the result recovers the hazards of the real world.

We therefore propose \dataset{}, a benchmark for sidewalk hazard reconstruction. It tries to answer a question---does a reconstruction from consumer phone capture contain the hazard a survey-grade instrument finds? \dataset{} comprises twelve Los Angeles sidewalk sites with 17 hazard spots, graded by ADA-derived tiers, each captured with an iPhone and with a multi-station terrestrial laser scanner. We evaluate twelve reconstruction methods on single frames and on fused surfaces at every spot, both with each method's raw output and with its scale taken from the phone's LiDAR. Furthermore, we introduce a Hazard Index (HI), the F1 score between a reconstruction's hazard cells and the scanner's, to score hazard recovery directly. To show that reconstruction accuracy matters downstream, we build digital twins of the same spots whose collision geometry differs only in the surface---flat ground, each reconstruction, and the laser scan---and report the Traversal Success Rate (TSR) of two sidewalk-navigation policies on each, alongside street trials of the same robot.

Our results show a wide gap between phone-based reconstructions and survey-grade scans. None of the models claiming metric depth recovers accurate sidewalk scale: single-frame depth is off by 25--78\%, and fused surfaces produce three to eight times the LiDAR's false-alarm area. With per-frame LiDAR scale and ARKit poses, $\pi^4$~\cite{pi4}, VGGT-$\Omega$~\cite{vggtomega}, and $\pi^3$~\cite{pi3} match the phone's LiDAR in hazard recovery (HI 0.39--0.40 vs.\ 0.37) with less false-alarm area (0.21--0.29 vs.\ \SI{0.40}{\meter\squared}). At their own poses, however, performance drops by half, likely because errors in the predicted poses misalign frames during fusion. Even with ARKit poses and LiDAR scale, the best methods reach an HI of at most 0.40, against 1.0 for a perfect match with the TLS reference.

In simulation, these leading methods and iPhone LiDAR inflate the robot's pass rate to 49--55\%, versus 43\% on the TLS twin. Similar geometry does not mean similar traversal: at spot~6-2, four reconstructions within \SI{1}{\milli\meter} in whole-spot RMSE yield pass rates from 0\% to 45\%. Across all spots and methods, geometry scores rank methods overall but do not predict traversal at a given spot.

In summary, we contribute (1)~a new benchmark, \dataset{}, for sidewalk hazard reconstruction with ADA-derived tiers, pairing a survey-grade laser reference with consumer phone capture at 17 hazard spots; (2)~two new measures, a Hazard Index and a Traversal Success Rate, and an evaluation of twelve reconstruction methods on single frames, fused surfaces and simulated traversal; and (3)~the finding that current models lack consistent metric scale and accurate poses on sidewalks, that a phone's LiDAR and ARKit supply both, and that a substantial gap to the TLS reference remains.

\color{black}
\section{Related Work}
\begin{figure*}[!t]
\centering
\includegraphics[width=\textwidth]{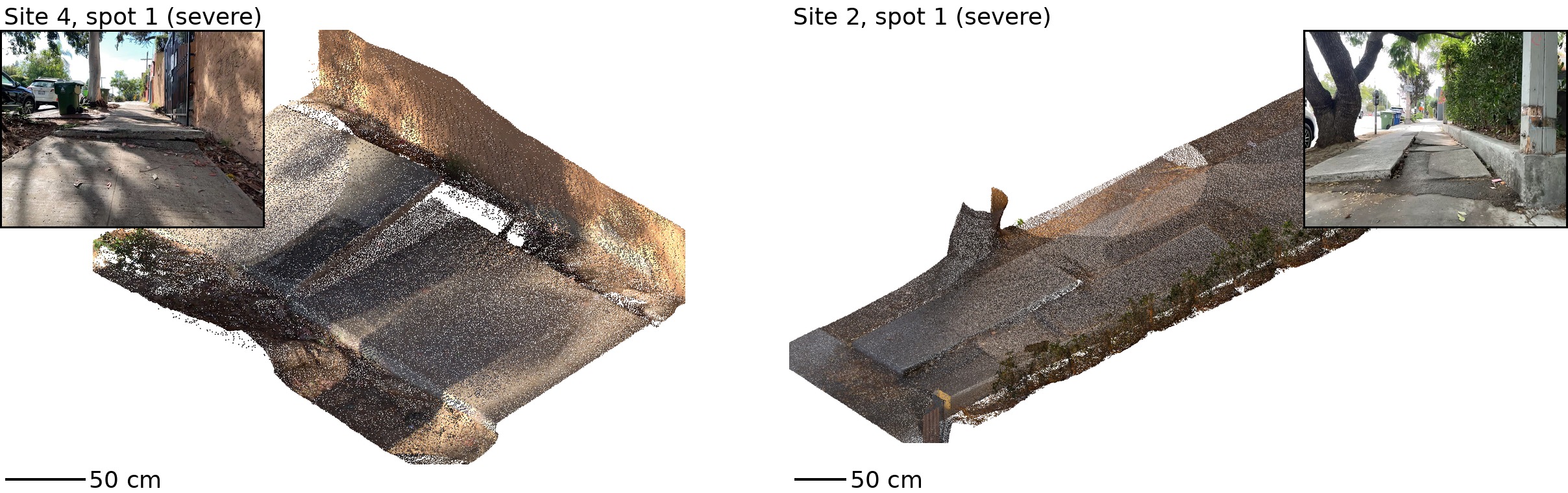}
\caption{\textbf{Data example.} The TLS point cloud, with an iPhone frame inset, at spot 4-1 and 2-1.}
\label{fig:spotviews_main}
\vspace{-4pt}
\end{figure*}

\leadin{Sidewalk and road-surface sensing.} Jiang et al.~\cite{jiang2022} detected trip hazards from vertical displacement at slab joints using a low-cost mobile LiDAR scan. Liu et al.~\cite{liu2024assets} classified surface condition from street-level imagery as 2D categories, Project Sidewalk~\cite{projectsidewalk} crowdsources defect labels at city scale, and commercial survey robots~\cite{daxbot} deliver PROWAG-grade audits with dedicated laser and inclinometer hardware. For vehicles, RoadBEV, FastRSR, and BEV-GS~\cite{roadbev,fastrsr,bevgs} reconstruct metric road elevation in bird's-eye view against vehicle-mounted LiDAR, targeting potholes and ruts spread over meters of road, a scale at which an aggregate elevation metric suffices. None of this work evaluates a consumer or camera-only reconstruction against a survey-grade reference at the scale of a sidewalk hazard.

\leadin{Geometry foundation models.} Recent models estimate dense geometry from a single image~\cite{moge3,depthpro,da3}, from multiple views~\cite{vggt,vggtomega,pi3,pi4,mapanything,da3}, from video~\cite{vipe}, or from an image prompted with sparse LiDAR~\cite{promptda}. Some claim metric output; others are defined only up to scale. They are evaluated on room-scale and driving-scale benchmarks~\cite{nyuv2,scannet,kitti} whose reference noise exceeds a sidewalk hazard, usually after scaling each prediction to the ground truth, which hides scale error; their accuracy at the hazard scale, and their metric claims, are untested.

\leadin{Reconstruction benchmarks and fine-detail metrics.} ScanNet++~\cite{scannetpp}, ETH3D~\cite{eth3d}, and Tanks and Temples~\cite{tanksandtemples} score reconstruction against laser scans, but of rooms and buildings, with aggregate error over the scene. E3D-Bench~\cite{e3dbench} and SpatialBench~\cite{spatialbench} compare many geometry foundation models across depth, pose, and reconstruction tasks, again with scene-level scores on existing indoor, object, and driving datasets. Depth Anything~3~\cite{da3} fuses predicted depth with and without ground-truth poses and scores the fused surface by F1, separating pose error from depth error. MoGe-3~\cite{moge3} argues that aggregate error hides local structure, and scores fine-detail regions derived from the ground truth, after a per-region shift with a shared global scale. Our hazard evaluation follows this region-based idea, with the region defined by the laser-measured hazard.

\leadin{Simulation for sidewalk robots.} Vid2Sim~\cite{vid2sim} builds navigable environments from sidewalk video and removes the reconstructed ground from its collision mesh, and GaussGym~\cite{gaussgym} builds its collision meshes from VGGT~\cite{vggt}. MetaUrban~\cite{metaurban} generates urban scenes procedurally, and SidewalkBench~\cite{sidewalkbench} evaluates navigation policies in Isaac~Sim on procedural and scanned scenes. Wanderland~\cite{wanderland} captures hundreds of urban scenes with a handheld LiDAR-inertial-visual scanner and shows that image-only pipelines degrade geometric grounding and, through it, navigation evaluation. These works use simulation to train or evaluate policies; \dataset{} uses it to evaluate reconstructions, against a twin built from a survey-grade scan.

\section{The \dataset{} Benchmark}
\label{sec:task}
We start by describing our data collection and dataset in Sec.~\ref{sec:capture}, pairing terrestrial laser scans with consumer phone captures across twelve Los Angeles sites. To score hazard geometry directly, we define ADA-derived hazard tiers, along with hazard faces and masks, in Sec.~\ref{sec:hazard}, and introduce our evaluation metrics---including the Hazard Index and Traversal Success Rate---in Sec.~\ref{sec:metrics}. We then summarize the twelve methods we evaluate in Sec.~\ref{sec:dataset}, and detail the four study protocols (per-frame, per-spot, simulation, and real world) in Sec.~\ref{sec:protocol}.
\subsection{Data}
\label{sec:capture}
We scanned each site with a Leica BLK360~G2 terrestrial laser scanner, \SI{4}{\milli\meter} at \SI{10}{\meter} per scan~\cite{blk360spec}. Each site was captured from multiple stations (4--20, median~7) and registered together in Leica Register~360; registration details are in the Appendix. This is our ground truth, which we call the \emph{TLS reference}.

We captured the same sites with an iPhone~12~Pro, using the Stray Scanner app on a DJI handheld gimbal held at knee height (a median \SI{0.59}{\meter} above the ground), while walking along the line a robot would take. Each recording has RGB video at $1920\times1440$ and \SI{60}{fps}, LiDAR depth at $256\times192$ with per-pixel confidence~\cite{luetzenburg2021}, per-frame intrinsics, and ARKit poses~\cite{arkit} (Apple's visual-inertial odometry, which fuses camera tracking with IMU readings); recordings last 20--\SI{73}{\second}. All recordings were captured in the afternoon, between 2 and 7\,pm. These recordings are the input to every method.

\begin{figure*}[p]
  \raggedright
  \includegraphics[width=0.6430\textwidth]{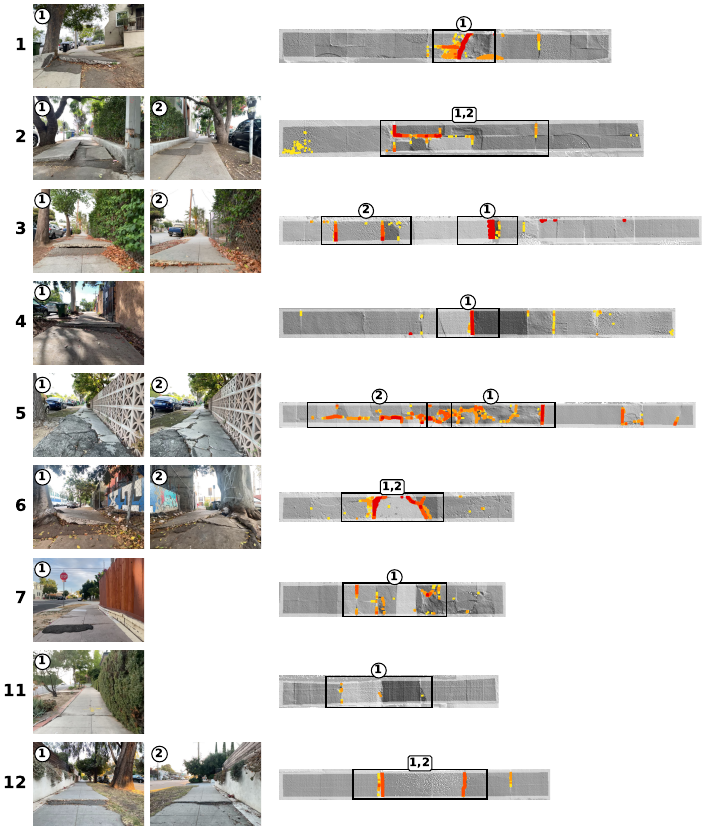}\\[6pt]
  \includegraphics[width=0.9700\textwidth]{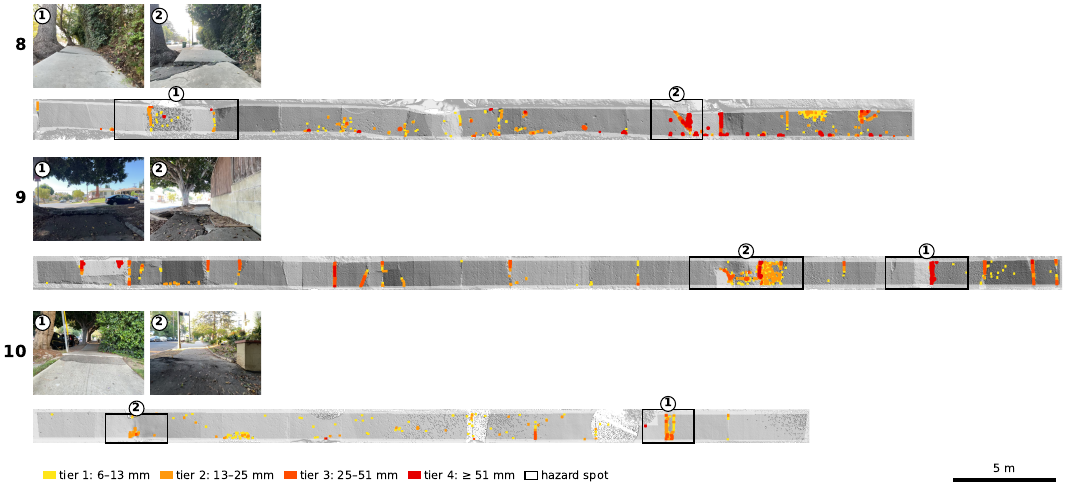}
  \renewcommand{\thefigure}{C.3}\caption{\textbf{Dataset overview.} Each row is one site. Photos: iPhone frames at the hazard spots. Strips: the TLS scan of the sidewalk seen from above, with hazard cells colored by tier and numbered boxes marking where each photo was taken. All strips share one scale. The three longest sites (8--10) are at the bottom.}
  \label{fig:dataset}
\end{figure*}

\begin{figure*}[p]
  \centering
  \includegraphics[width=\textwidth,height=0.9\textheight,keepaspectratio]{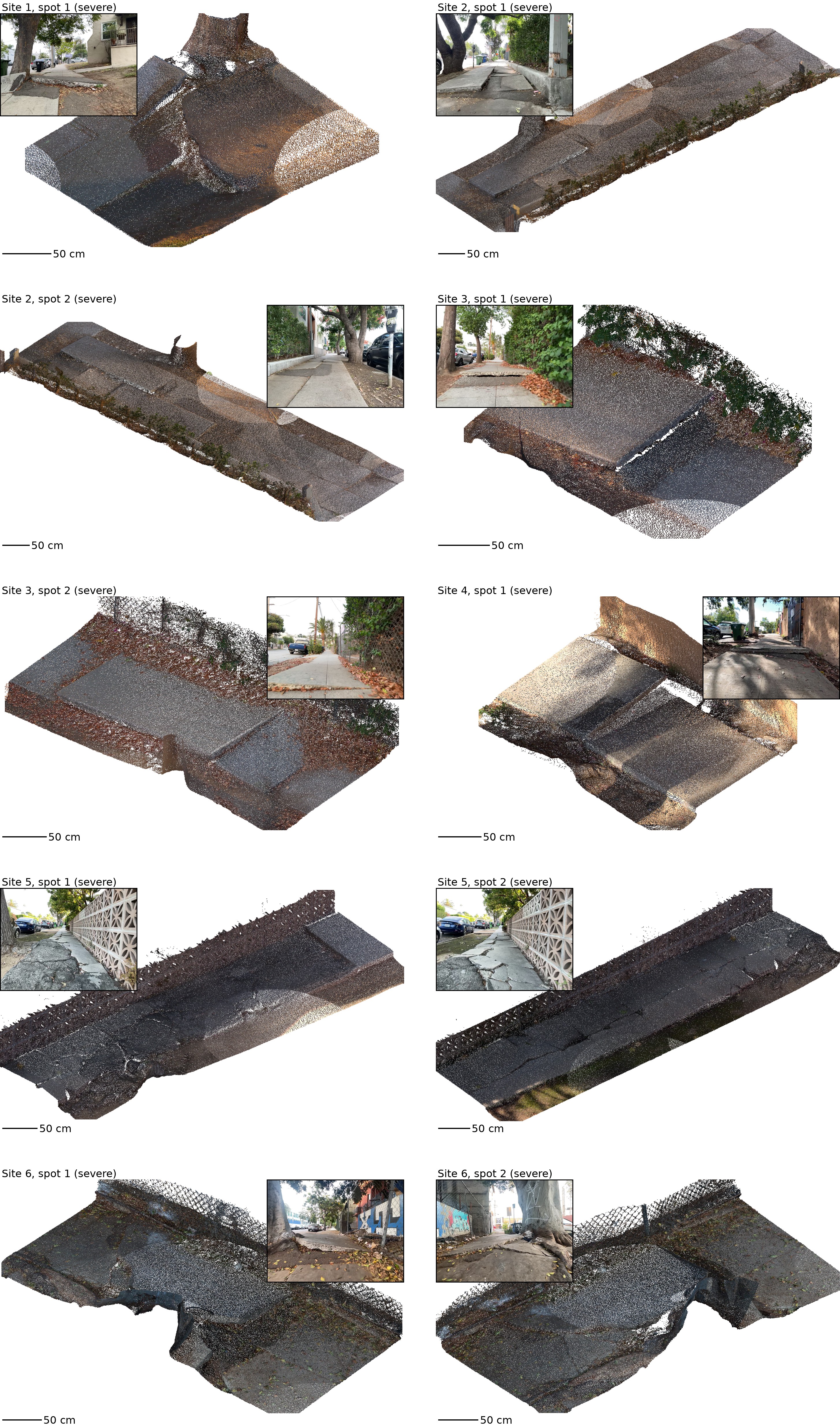}
  \renewcommand{\thefigure}{C.4}\caption{\textbf{Dataset overview.} Sites 1--6. Axonometric view point cloud with site photo at each spot.}
  \label{fig:spotviews_a}
\end{figure*}

\begin{figure*}[p]
  \centering
  \includegraphics[width=\textwidth,height=0.9\textheight,keepaspectratio]{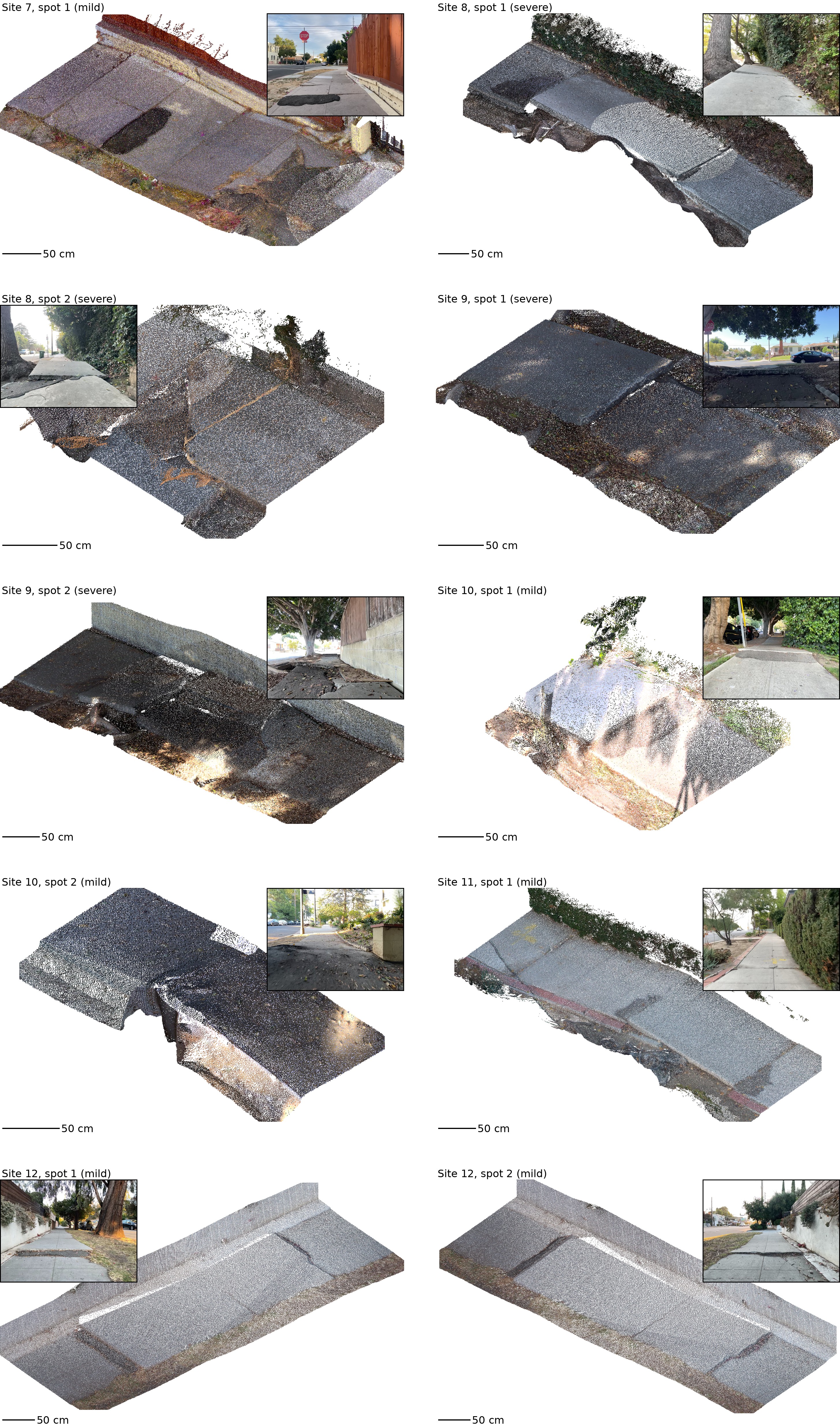}
  \renewcommand{\thefigure}{C.5}\caption{\textbf{Dataset overview.} Sites 7--12. Axonometric view point cloud with site photo at each spot.}
  \label{fig:spotviews_b}
\end{figure*}

The dataset covers twelve sites in five Los Angeles neighborhoods and 17 spots (Appendix, Table~\ref{tab:sites} and Figs.~\ref{fig:sitemap}--\ref{fig:spotviews_b}). Sites are complete corridors, 10--\SI{50}{\meter} long; spots are hazard locations within sites. One site is commercial, eight are residential, and three are mixed. The hazards include root heave and lifted slabs, slab offsets, broken curb returns, and settled joints (examples in Fig.~\ref{fig:spotviews_main}).

The \emph{evaluation area} at each site is a polygon we drew by hand on the TLS reference, outlining the walkway so that walls, planters, parked objects, and the road are left out. Whole-spot error is measured inside this area, and hazards are counted on it and \SI{10}{\centi\meter} beyond.

\subsection{Hazard}

\label{sec:hazard}
ADA~\S303~\cite{ada2010} allows a change in level of up to 1/4~in (\SI{6}{\milli\meter}) as a vertical step and up to 1/2~in (\SI{13}{\milli\meter}) with a bevel no steeper than 1:2; anything higher must be ramped. We grade hazards in four \emph{tiers} by step height: 6--\SI{13}{\milli\meter} (needs a bevel), 13--\SI{25}{\milli\meter} (beyond the standard), 25--\SI{51}{\milli\meter}, and above \SI{51}{\milli\meter}. The first two boundaries are the ADA limits; the upper two (1 and 2~in) are our extension, so that hazards beyond what the standard permits are still graded by severity. The tiers grade geometry only; whether a wheelchair, stroller, or robot can pass also depends on its own step limit and on the clear width.

A \emph{hazard face} is a connected set of points steeper than 1:2 with a local rise of at least \SI{6}{\milli\meter}, kept if it is at least \SI{10}{\centi\meter} long (parameters in the Appendix). Each face is grown into a \emph{hazard mask} with SAM~2~\cite{sam2} on an oblique orthographic render (\ang{35}) of the TLS reference, and kept within \SI{6}{\centi\meter} of the face (Appendix, Fig.~\ref{fig:mask_examples}). The mask is built once per spot from the TLS reference, shared by every method, and never computed from a reconstruction.

\subsection{Metrics}
\label{sec:metrics}
We score reconstruction error at two ranges, per-frame and per-spot.
The per-frame error is the depth error of a single frame against the TLS reference over every pixel with reference depth.
We further evaluate masked error, which is the depth error along the view ray inside the hazard mask, over the part the method covers; it evaluates the reconstruction locally, at the hazard. Depth errors are reported as RMSE and as AbsRel, the error relative to the reference depth. 
For the per-spot error, we report whole-spot RMSE as the elevation error of a fused surface over the evaluation area, as well as false-alarm area, which stands for the amount of hazard that does not exist in the reference but has been falsely created by a method: the area of a method's hazard cells that lie more than \SI{5}{\centi\meter} from any reference hazard, in \si{\meter\squared}. While depth and elevation errors follow existing reconstruction practice, false-alarm area and the following metrics are introduced for sidewalk hazard evaluation.

\leadin{Hazard Index.} On a \SI{2}{\centi\meter} grid, let $H$ and $\hat{H}$ be the reference's and a method's hazard cells, $d(c, S)$ the distance from cell $c$ to the nearest cell of $S$, $\tau = \SI{5}{\centi\meter}$, and $[\cdot]$ equal to 1 when its condition holds and 0 otherwise. The Hazard Index (HI) is the F1 score (harmonic mean) of hazard precision $P$ and recall $R$:
\begin{equation}
\begin{aligned}
R &= \frac{1}{|H|}\sum_{c \in H} \bigl[d(c, \hat{H}) \le \tau\bigr], \quad
P = \frac{1}{|\hat{H}|}\sum_{c \in \hat{H}} \bigl[d(c, H) \le \tau\bigr],\\
\mathrm{HI} &= \frac{2PR}{P + R}.
\end{aligned}
\label{eq:hi}
\end{equation}
It measures how well a method recovers the hazard in the reference without creating false alarms, in parallel to the whole-spot RMSE and the masked RMSE.

\leadin{Traversal Success Rate.} The Traversal Success Rate (TSR) is the number of passing trials over all $N$ trials, pooled across all policies and spots:
\begin{equation}
\mathrm{TSR} = \frac{1}{N}\sum_{k=1}^{N} \bigl[\text{trial } k \text{ passes}\bigr].
\label{eq:tsr}
\end{equation}
It is a downstream read of robot performance. A method's TSR is read against the TSR obtained on the TLS reference: the closer the two, the better the reconstruction reproduces the robot's outcome.

\subsection{Methods}
\label{sec:dataset}
We benchmark recent geometry reconstruction works with state of the art performance, and they fall into four groups. The \emph{single-view} models predict metric depth from one image: MoGe-3~\cite{moge3}, Depth Pro~\cite{depthpro}, and DA3-Metric~\cite{da3} (fusion setting in Sec.~\ref{sec:protocol}). The \emph{multi-view} models predict both depth and camera poses from several images. $\pi^4$~\cite{pi4}, DA3-Nested~\cite{da3}, and MapAnything~\cite{mapanything} claim metric scale;   VGGT~\cite{vggt}, VGGT-$\Omega$~\cite{vggtomega}, and $\pi^3$~\cite{pi3}, recover geometry only up to an unknown scale. 
The \emph{optimization-based SLAM} pipeline, ViPE~\cite{vipe}, estimates near-metric depth and poses from the whole video and is scored with the metric models. The two \emph{LiDAR} methods are the iPhone LiDAR (confidence~2), used as measured, and Prompt Depth Anything~\cite{promptda}, which refines the LiDAR depth with the RGB image. Note that the iPhone LiDAR is sparse: its depth map is $256\times192$, against a $1920\times1440$ image. More method details are listed in the Appendix (Table~\ref{tab:checkpoints}). 

\subsection{Experiment Protocols}
\label{sec:protocol}
We run four studies: per-frame, per-spot, simulation, and real world. In the first two, every method is scored at two scale levels. At the \emph{raw} level, the seven models that claim metric scale keep their own scales, and the three without one (VGGT, VGGT-$\Omega$, $\pi^3$) are left blank; Prompt Depth Anything takes the iPhone LiDAR as input and is metric through it. At the \emph{scaled} level, the models take a per-frame scale reference from the iPhone LiDAR: one median ratio per frame. The iPhone LiDAR is never scaled.

\leadin{The per-frame study} compares each method's depth map pixel by pixel against a rendered TLS reference. To evaluate a single iPhone image against the 3D TLS scan, we place a virtual camera inside the TLS model matching the iPhone's real-world capture viewpoint. Starting from the frame's ARKit pose, we refine the virtual camera pose via rigid ICP between the frame's LiDAR points and the TLS scan (with scale fixed and hazards excluded) and render the TLS depth from that final pose. We select up to four frames per spot at camera-to-hazard distances between 1 and \SI{3}{\meter} (rule in the Appendix), which gives 55 frames across all 17 spots. A spot's score is the mean over its frames.

\leadin{The per-spot study} 
fuses every third depth map of the walk into one surface per site via truncated signed distance function (TSDF) fusion~\cite{curless1996}, scored within each spot's window (fusion parameters in the Appendix). Before fusion, all depth maps are resampled to the LiDAR's $256\times 192$ resolution so every method is fused at the same resolution. In the main experiment, all methods are fused at the ARKit poses under both the raw and LiDAR-scaled settings. To align reconstructions with the TLS reference, we register the fused iPhone LiDAR surface to the TLS scan via a coarse alignment from manually picked points, then rigid ICP at each spot---without altering scale---and apply that same rigid transformation to every other method. Across the 17 spots, the aligned iPhone LiDAR matches the TLS reference within a whole-spot RMSE of 4--\SI{18}{\milli\meter} (mean \SI{10}{\milli\meter}), bounding the combined error from registration and minor scene changes.

To isolate scale error from camera pose error, we run two diagnostic variants (Appendix, Table~\ref{tab:ladder}) against the main setting above (per-frame LiDAR scale, ARKit poses). First, in the \emph{own-pose} variant, the multi-view models and ViPE are fused using their own predicted camera poses (with per-frame LiDAR scale) rather than ARKit poses, placed at each spot by aligning their predicted camera trajectory to the iPhone's ARKit trajectory. Second, in the \emph{one-scale} variant, each method is fused at the ARKit poses using a single median TLS-to-prediction depth ratio across the spot's frames instead of per-frame LiDAR scaling.

\leadin{The use of TLS.} Since the iPhone and TLS captures don't share a coordinate system, we use the TLS scan as an anchor to align the iPhone captures with it, including the pose alignment of the virtual camera in the per-frame study and rigid ICP (no scale) in the per-spot study. All methods in the main experiments have the same TLS alignment for fair comparison. TLS is also used in some other places in assisting the experiments: frame selection along the path of travel in the per-frame study, and computing the single scale factor in the Appendix's one-scale diagnostic variant (Tables~\ref{tab:perspot_all_global} and~\ref{tab:ladder}) to separate overall scale error from frame-to-frame scale inconsistency and pose error.

\leadin{The simulation study} drives a robot over each method's surface. The geometry is the main per-spot reconstruction setting (per-frame LiDAR scale, ARKit poses). Each surface becomes the collision surface of a \emph{digital twin}; the digital twins share one appearance and differ only in that surface. There are 14: the TLS reference (the TLS twin), the iPhone LiDAR as measured, a flat plane, and the eleven other methods. The study runs in Isaac Sim~6.1 with the SidewalkBench pipeline~\cite{sidewalkbench} and its Coco robot asset, on \SI{220}{\milli\meter} wheels. The policies are OpenPilot~\cite{openpilot} and FlowPilot~\cite{flowpilot}, the top performers in SidewalkBench, with 10 trials per policy per method at each of the 20 simulated spot-directions (the 17 spots, three of them also driven in reverse and labelled 2-2, 6-2, and 12-2), 5{,}600 trials in total; the same 10 starting points are used on every surface and for both policies. A trial passes when the robot reaches the end of the spot's route, and fails if it is \emph{stuck} or \emph{off sidewalk} (thresholds in the Appendix).

\leadin{The real-world study} runs the same two policies on the street with a Coco robot~\cite{cocorobotics}. At each spot we ran up to 5 trials per policy (2 at spot~6-2, where the session was stopped after four flips), and one manual trial as the upper-bound reference of the robot's capacity. A Permobil M3 Corpus power wheelchair~\cite{permobil-m3} (Fig.~\ref{fig:teaser}) is used for qualitative comparisons only; specifications of both are in the Appendix.

\section{Experiments}
\label{sec:experiments}
We evaluate twelve methods on \dataset{} across four studies: per-frame depth (Sec.~\ref{sec:perframe_results}), per-spot fused surfaces (Sec.~\ref{sec:results}), simulated traversal (Sec.~\ref{sec:real2sim}), and real-world street trials (Sec.~\ref{sec:street}).

\subsection{Per-frame Reconstruction}
\label{sec:perframe_results}
We studied the per-frame performance of the models, comparing their raw output with the scaled output that takes the iPhone LiDAR as scale reference. All models except the two that use the LiDAR (the iPhone LiDAR and Prompt Depth Anything) perform badly in raw output, in both whole-frame and masked AbsRel: the mean whole-frame AbsRel is 51.8\% (25--78\%), and the mean masked AbsRel is 54.4\% (27--87\%). This indicates that raw predictions are dominated by scale error rather than a breakdown of local geometry: the numbers improve drastically in the scaled counterpart, where the mean whole-frame AbsRel is 5.3\% (3.6--7.6\%) and the mean masked AbsRel is 3.9\% (1.9--6.7\%). RMSE shows a similar pattern (Table~\ref{tab:main_perframe}, Fig.~\ref{fig:perframe_main}; every method from one frame in the Appendix, Fig.~\ref{fig:perframe_site1}).

\begin{table*}[!t]
\caption{Summaries of per-frame study results. AbsRel and RMSE (mm) over TLS pixels. m-: inside the TLS hazard mask. Scaled: each model multiplied by one median ratio to the frame's own iPhone LiDAR. * no metric scale, not scored raw. Bold: best per column. $\pm$: sample standard deviation over the spots, on AbsRel only.}
\label{tab:main_perframe}
\centering
\scriptsize
\setlength{\tabcolsep}{4pt}
\begin{tabular}{lcccc@{\hspace{10pt}}cccc}
\toprule
 & \multicolumn{4}{c}{Raw output} & \multicolumn{4}{c}{Scaled to the iPhone LiDAR, per frame} \\
\cmidrule(lr){2-5} \cmidrule(lr){6-9}
Method & AbsRel$\times$100 & RMSE & m-AbsRel$\times$100 & m-RMSE & AbsRel$\times$100 & RMSE & m-AbsRel$\times$100 & m-RMSE \\
\midrule
iPhone LiDAR & \textbf{1.8}{\tiny$\,\pm\,$0.5} & \textbf{84} & \textbf{2.1} & \textbf{50} & \textbf{1.8}{\tiny$\,\pm\,$0.5} & \textbf{84} & 2.1 & \textbf{50} \\
\midrule
Prompt Depth Anything & 4.6{\tiny$\,\pm\,$1.9} & 243 & 4.1 & 107 & 3.6{\tiny$\,\pm\,$1.8} & 237 & 2.9 & 86 \\
DA3-Metric & 25.0{\tiny$\,\pm\,$18.3} & 528 & 26.6 & 429 & 7.6{\tiny$\,\pm\,$1.9} & 324 & 6.2 & 134 \\
MoGe-3 & 65.6{\tiny$\,\pm\,$26.7} & 1171 & 70.5 & 1177 & 6.0{\tiny$\,\pm\,$1.6} & 307 & 4.6 & 110 \\
Depth Pro & 31.5{\tiny$\,\pm\,$14.4} & 848 & 30.4 & 544 & 7.4{\tiny$\,\pm\,$2.7} & 567 & 5.4 & 131 \\
DA3-Nested & 61.3{\tiny$\,\pm\,$24.3} & 1250 & 63.3 & 1112 & 5.7{\tiny$\,\pm\,$3.4} & 370 & 4.4 & 128 \\
MapAnything & 44.1{\tiny$\,\pm\,$16.5} & 850 & 45.6 & 770 & 4.5{\tiny$\,\pm\,$3.1} & 266 & 3.1 & 79 \\
VGGT* & -- & -- & -- & -- & 4.5{\tiny$\,\pm\,$2.6} & 226 & 2.6 & 76 \\
VGGT-$\Omega$* & -- & -- & -- & -- & 3.6{\tiny$\,\pm\,$2.2} & 189 & \textbf{1.9} & 60 \\
$\pi^3$* & -- & -- & -- & -- & 3.7{\tiny$\,\pm\,$2.2} & 244 & 2.4 & 91 \\
$\pi^4$ & 57.8{\tiny$\,\pm\,$26.0} & 1049 & 57.4 & 968 & 3.6{\tiny$\,\pm\,$2.5} & 230 & \textbf{1.9} & 57 \\
ViPE & 77.7{\tiny$\,\pm\,$23.3} & 1308 & 87.2 & 1498 & 6.8{\tiny$\,\pm\,$1.8} & 263 & 6.7 & 147 \\
\bottomrule
\end{tabular}
\end{table*}

\begin{figure*}[!t]
\centering
\includegraphics[width=\textwidth]{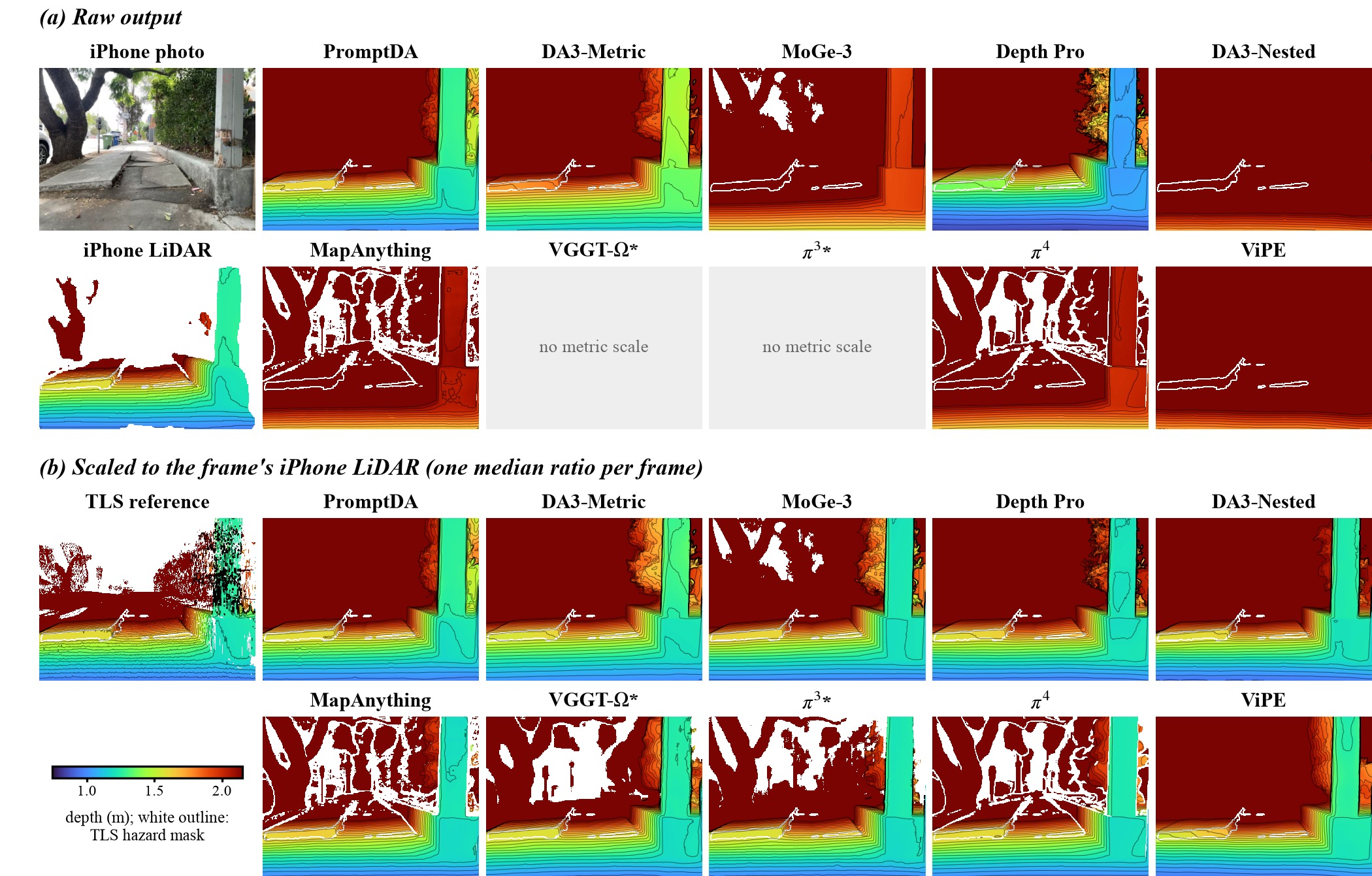}
\caption{\textbf{Qualitative results of per-frame study.} Spot 2-1. All on one color scale. White outline: TLS hazard mask. (a) Raw output of every method, VGGT-$\Omega$ and $\pi^3$ (*) have no metric scale; (b) each model scaled to the frame's own iPhone LiDAR by one median ratio, models in the same cells. The iPhone LiDAR is shown as measured. VGGT, superseded by VGGT-$\Omega$, is in the tables only.}
\label{fig:perframe_main}
\vspace{-5pt}
\end{figure*}

\subsection{Per-spot Reconstruction}
\label{sec:results}
\begin{figure*}[p]
\centering
\includegraphics[width=\textwidth,height=0.9\textheight,keepaspectratio]{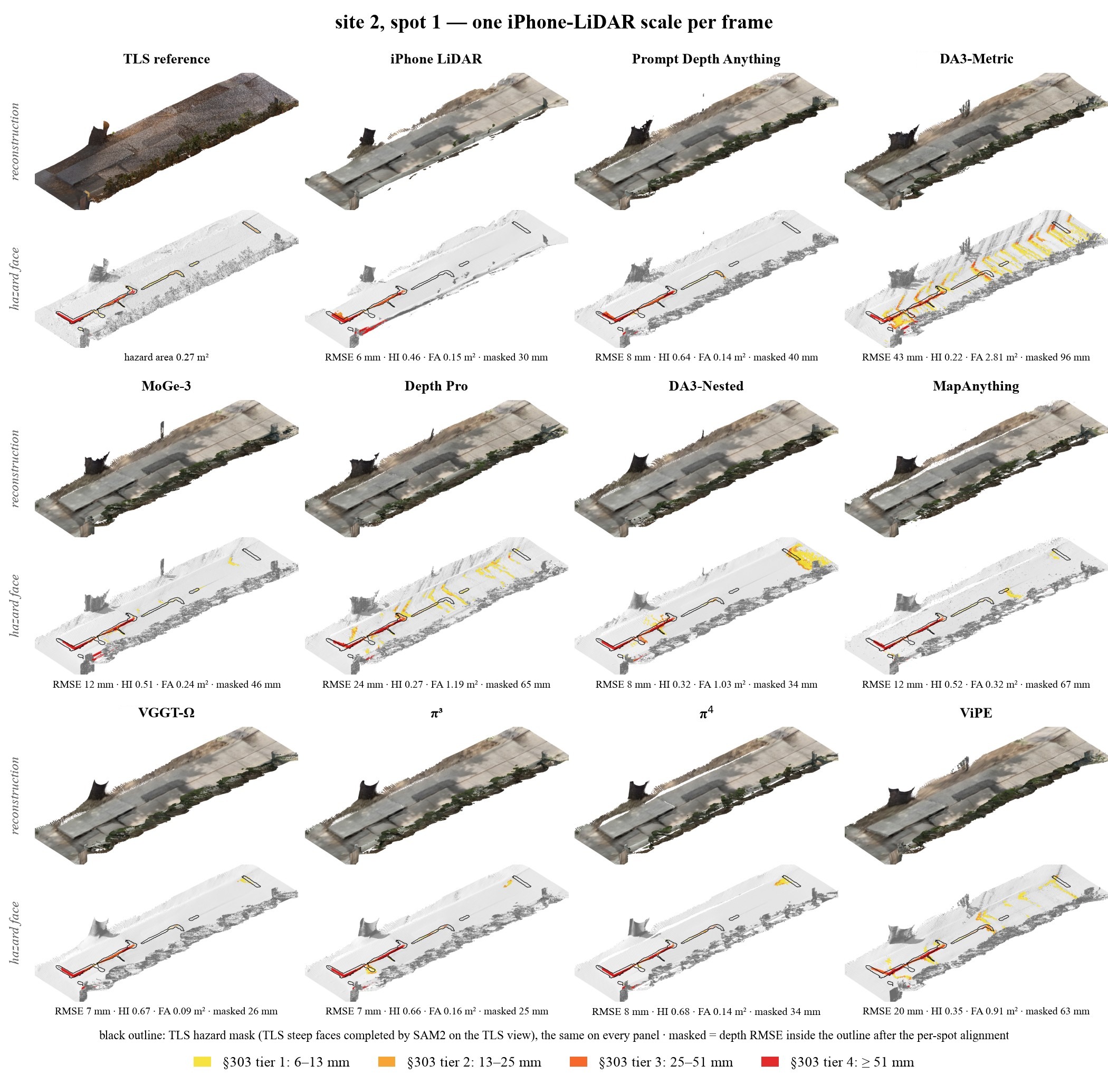}
\caption{\textbf{Qualitative results of per-spot study.} Spot 2-1. Every method scaled per frame to the frame's own iPhone LiDAR (one median ratio) and fused at the ARKit poses; the iPhone LiDAR is used as measured. Each method has two panels: its reconstruction in its own color, and its hazard faces over the shaded surface, with TLS hazard mask outlined in black. VGGT, superseded by VGGT-$\Omega$, is in the tables only.}
\label{fig:perspot_main}
\end{figure*}

We studied the performance of the models at each hazard spot, comparing their raw and scaled output. All models except the two that use the LiDAR perform badly in raw output, in whole-spot RMSE, masked RMSE, and HI. Scale alignment at each frame largely improves them (Table~\ref{tab:main_perspot}; qualitative example at spot~3-1 in the Appendix, Figs.~\ref{fig:perspotraw_3_1} and~\ref{fig:perspotpf_3_1}), confirming that scale is the largest error in the raw output. With each frame scaled to its own iPhone LiDAR and fused at the ARKit poses, $\pi^4$, VGGT-$\Omega$ and $\pi^3$ tie the iPhone LiDAR in HI (0.39--0.40 vs.\ 0.37; $p \ge 0.31$) with fewer false alarms (0.21--0.29 vs.\ 0.40\,m$^2$; $p \le 0.02$), by a paired Wilcoxon test over the 17 spots (Fig.~\ref{fig:perspot_main}). Spot-to-spot variance remains high (Table~\ref{tab:main_perspot} also gives the standard deviation over spots, $\pm$0.20--0.24 for the iPhone LiDAR and the leading models; every method at every spot in the Appendix, Table~\ref{tab:perspot_all_perframe}). The other multi-view models reach 0.27--0.29, Prompt Depth Anything 0.35, and the single-view models 0.17--0.23. To separate scale from pose, we change one at a time (Appendix, Table~\ref{tab:ladder}). With one scale per spot instead of one per frame, the leading models fall from 0.39--0.40 to 0.31--0.33; at their own poses instead of ARKit's, they fall to 0.20--0.24. Even after scaling, fused surfaces still depend heavily on the phone's poses, so the phone supplies two things the models lack: consistent scale and accurate poses. With the LiDAR as scale reference and the ARKit poses, the best visual models can achieve LiDAR-like performance at deployment.

\begin{table*}[!t]
\caption{Summaries of per-spot study results. RMSE (mm): whole-spot RMSE; m-RMSE (mm): depth error inside the TLS hazard mask; HI: Hazard Index; FA: false-alarm area. Raw: fused as output at the ARKit poses; scaled: each frame scaled to its iPhone LiDAR, then fused. * no metric scale, not scored raw. Bold: best per column (highest HI). $\pm$: sample standard deviation over the spots, on HI.}
\label{tab:main_perspot}
\centering
\scriptsize
\setlength{\tabcolsep}{4pt}
\begin{tabular}{lcccc@{\hspace{10pt}}cccc}
\toprule
 & \multicolumn{4}{c}{Raw output} & \multicolumn{4}{c}{Scaled to the iPhone LiDAR, per frame} \\
\cmidrule(lr){2-5} \cmidrule(lr){6-9}
Method & RMSE & m-RMSE & HI & FA (m$^2$) & RMSE & m-RMSE & HI & FA (m$^2$) \\
\midrule
iPhone LiDAR & \textbf{10.0} & \textbf{45} & \textbf{0.37}{\tiny$\,\pm\,$0.20} & \textbf{0.40} & \textbf{10.0} & 45 & 0.37{\tiny$\,\pm\,$0.20} & 0.40 \\
\midrule
Prompt Depth Anything & 18.6 & 65 & 0.33{\tiny$\,\pm\,$0.19} & 0.58 & 13.3 & 49 & 0.35{\tiny$\,\pm\,$0.20} & 0.53 \\
DA3-Metric & 200.6 & 341 & 0.15{\tiny$\,\pm\,$0.09} & 2.68 & 51.3 & 114 & 0.17{\tiny$\,\pm\,$0.12} & 1.77 \\
MoGe-3 & 433.2 & 746 & 0.15{\tiny$\,\pm\,$0.07} & 3.01 & 29.1 & 100 & 0.23{\tiny$\,\pm\,$0.17} & 0.86 \\
Depth Pro & 166.8 & 316 & 0.17{\tiny$\,\pm\,$0.11} & 2.77 & 35.0 & 97 & 0.19{\tiny$\,\pm\,$0.10} & 1.22 \\
DA3-Nested & 343.0 & 591 & 0.17{\tiny$\,\pm\,$0.10} & 1.93 & 21.2 & 79 & 0.28{\tiny$\,\pm\,$0.19} & 0.68 \\
MapAnything & 257.8 & 439 & 0.12{\tiny$\,\pm\,$0.10} & 1.04 & 19.1 & 79 & 0.29{\tiny$\,\pm\,$0.18} & 0.45 \\
VGGT* & -- & -- & -- & -- & 16.3 & 50 & 0.27{\tiny$\,\pm\,$0.16} & 0.71 \\
VGGT-$\Omega$* & -- & -- & -- & -- & 10.8 & 45 & \textbf{0.40}{\tiny$\,\pm\,$0.24} & 0.24 \\
$\pi^3$* & -- & -- & -- & -- & 11.2 & \textbf{40} & 0.39{\tiny$\,\pm\,$0.22} & 0.29 \\
$\pi^4$ & 334.9 & 574 & 0.12{\tiny$\,\pm\,$0.09} & 1.24 & 11.7 & 47 & \textbf{0.40}{\tiny$\,\pm\,$0.21} & \textbf{0.21} \\
ViPE & 441.2 & 797 & 0.13{\tiny$\,\pm\,$0.09} & 1.07 & 38.3 & 122 & 0.18{\tiny$\,\pm\,$0.13} & 0.91 \\
\bottomrule
\end{tabular}
\end{table*}

\subsection{Simulation}
\label{sec:real2sim}
\begin{figure*}[!t]
\centering
\includegraphics[width=\textwidth]{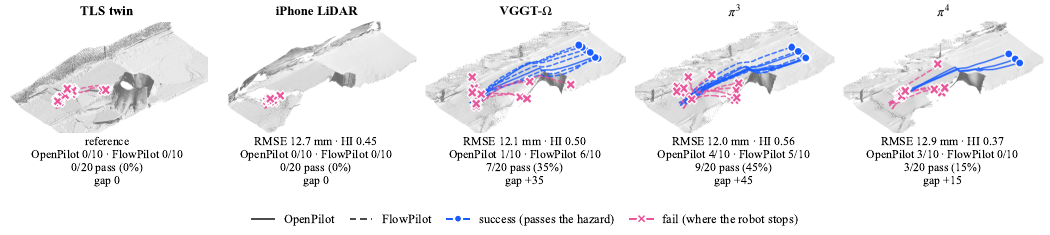}
\caption{\textbf{Whole-spot RMSE and robot behavior.} Robot pass rate at spot 6-2 on collision surfaces from four reconstruction methods with the same whole-spot RMSE. Gap: pass rate minus the TLS twin's, in percentage points, as in Table~\ref{tab:tsr}.}
\label{fig:sim_main}
\end{figure*}

\begin{table*}[!t]
\caption{Traversal Success Rate (TSR, \%). Passing trials over all trials, pooled over the 20 simulated spot-directions. $\Delta$: TSR difference to the TLS twin (method minus TLS). Street$^*$: real robot's pass rate on the street (at sites 5, 8, and 10, one street drive counts at both simulated spots). Flat: a plane with no geometry.}
\label{tab:tsr}
\centering
\scriptsize
\setlength{\tabcolsep}{3.5pt}
\begin{tabular}{l c@{\hspace{8pt}}ccc@{\hspace{8pt}}ccccccccccc}
\toprule
Policy & Street$^*$ & TLS & LiDAR & Flat & PromptDA & DA3-M & MoGe-3 & Depth Pro & DA3-N & MapAny. & VGGT & VGGT-$\Omega$ & $\pi^3$ & $\pi^4$ & ViPE \\
\midrule
OpenPilot & 64.9 & 52.0 & 65.0 & 97.0 & 54.5 & 39.5 & 48.0 & 51.0 & 63.5 & 0.0 & 31.0 & 65.5 & 61.0 & 59.5 & 45.0 \\
FlowPilot & 43.3 & 33.0 & 44.0 & 75.0 & 40.0 & 22.0 & 36.0 & 34.5 & 47.5 & 0.0 & 24.0 & 43.0 & 40.5 & 39.0 & 31.0 \\
\midrule
Overall & 54.5 & 42.5 & 54.5 & 86.0 & 47.2 & 30.8 & 42.0 & 42.8 & 55.5 & 0.0 & 27.5 & 54.2 & 50.8 & 49.2 & 38.0 \\
Gap ($\Delta$) & -- & -- & $+$12.0 & $+$43.5 & $+$4.7 & $-$11.7 & $-$0.5 & $+$0.3 & $+$13.0 & $-$42.5 & $-$15.0 & $+$11.7 & $+$8.3 & $+$6.7 & $-$4.5 \\
\bottomrule
\end{tabular}
\end{table*}

\begin{figure*}[p]
  \centering
  {\small\parbox{\textwidth}{\leadin{D. Simulation and real-world trials.} Fig.~\ref{fig:sim_4_1} shows the simulated runs on all fourteen collision surfaces at spot~4-1, and Fig.~\ref{fig:rmse_gap} plots whole-spot RMSE against the absolute pass-rate gap to the TLS twin for all 240 spot--method pairs. Fig.~\ref{fig:street_spots} shows the Coco robot at the 20 real spot-directions, one frame of trial footage each.}}
  \par\vspace{8pt}
  \parbox{\textwidth}{\small\leadin{Simulation starting positions.} Trial $k$ gets a lateral offset of $U(-1,1)\times$ lateral\_max, with lateral\_max $\le$ \SI{0.10}{\meter} (\SI{0.02}{\meter} at site~8), and a yaw offset of $U(-1,1)\times\ang{5}$. The draws come from one seed, and the same trial $k$ gets the same offset on every surface and for both policies. The goal is fixed per spot.}
  \par\vspace{10pt}
  \includegraphics[width=\textwidth,height=0.52\textheight,keepaspectratio]{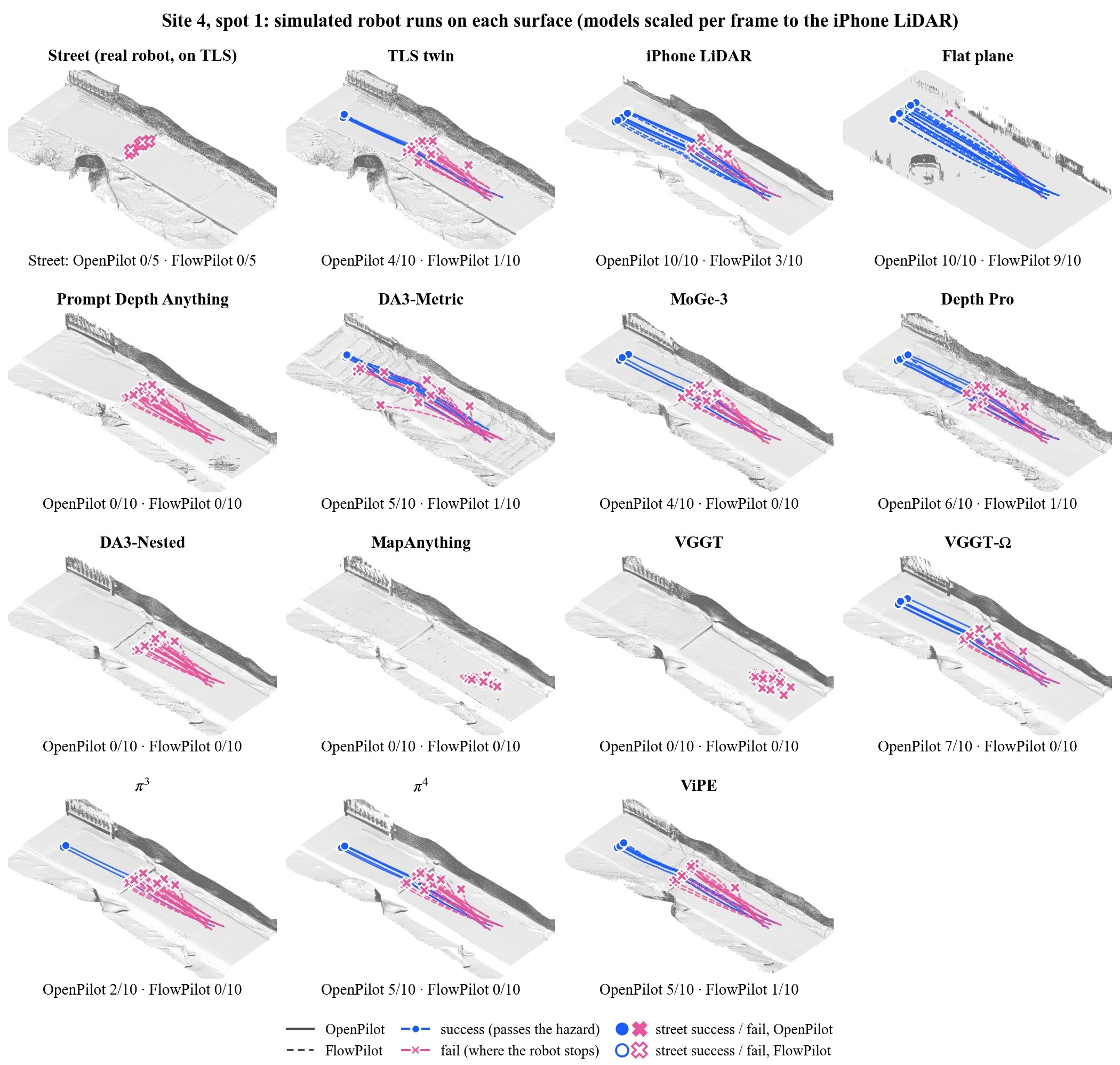}
  \renewcommand{\thefigure}{D.1}\caption{\textbf{Qualitative results of simulation.} Spot 4-1. Simulated runs on all fourteen collision surfaces: the TLS twin, the twelve methods, and a flat plane.}
  \label{fig:sim_4_1}
  \vspace{10pt}
  \includegraphics[width=0.78\textwidth]{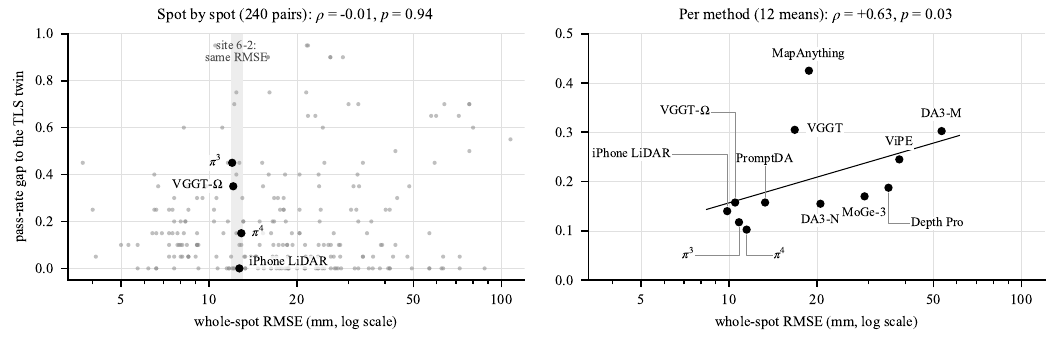}
  \renewcommand{\thefigure}{D.2}\caption{\textbf{Whole-spot RMSE against the pass-rate gap to the TLS twin.} Left: every method at every spot (240 pairs), with the four twins of Fig.~\ref{fig:sim_main} highlighted. Right: each method averaged over all spots.}
  \label{fig:rmse_gap}
\end{figure*}

We studied TSR on the hazard geometry created by each method, over 5{,}600 trials in total. Table~\ref{tab:tsr} shows a clear difference in TSR across methods (all fourteen surfaces at spot~4-1: Appendix, Fig.~\ref{fig:sim_4_1}). The cleanest case is the comparison between the flat plane and the TLS twin: the flat plane achieves a very high success rate, 86\% on average, against 43\% on the TLS twin. Over all 240 pairs of simulated spot and method, neither whole-spot RMSE ($\rho=-0.01$) nor HI ($\rho=-0.15$) predicts the pass-rate gap to the TLS twin. Averaged per method, both do track it ($\rho=+0.63$ and $-0.69$), so they rank methods but not spots (Appendix, Fig.~\ref{fig:rmse_gap}). One specific case supports this as well: at spot~6-2 (Fig.~\ref{fig:sim_main}), the iPhone LiDAR, VGGT-$\Omega$, $\pi^3$, and $\pi^4$ twins have almost the same whole-spot RMSE (12.0--\SI{12.9}{\milli\meter}), yet 0, 7, 9, and 3 of 20 runs pass on them, where none passes on the TLS twin. We conclude that, unlike the flat-ground assumption of previous work~\cite{vid2sim}, reconstruction quality has a significant impact on robot behavior, and the simulation result and TSR should supplement the geometry metrics in embodied-AI research and practice. The robot's success rate is hard to predict from the geometry numbers alone.

\subsection{Real-World Evaluation}
\label{sec:street}
We also conducted real-world experiments. The results in the Appendix (Fig.~\ref{fig:street_spots}) and the qualitative analysis show that a human operator can find the very narrow, and only, passable line on a partly broken sidewalk, and sometimes detours out of the sidewalk boundary and drives back to pass the hazard. The operator crossed at 14 of 17 drives (82\%), while OpenPilot passed 47 of 82 trials (57\%) and FlowPilot 27 of 82 (33\%). We also noticed that going down a hazard is more dangerous than climbing it: most failures leave the robot stuck before the step (79 of 90), but five of the six flips happen at site~6, where it drives off a raised edge.

\raggedbottom   %
\section{Conclusion}
This paper proposes the \dataset{} benchmark
for sidewalk hazard reconstruction. The study confirms that the sidewalk hazard is a critical part of sidewalk reconstruction and robot simulation, as it affects the robot's behavior: the TLS twin passes 43\% of runs and a flat ground 86\%. Our results also show a clear gap in the raw outputs of state-of-the-art visual models: even the ones that claim to be metric do not deliver consistent scale or accurate poses. A phone supplies both: with each frame scaled to the phone's LiDAR and fused at its ARKit poses, the best multi-view models match the LiDAR in HI with fewer false alarms. Geometry numbers alone do not predict the robot's success rate, so TSR should be reported beside them. Even the scaled reconstructions might not be enough for a serious ADA inspection: the tolerance is \SI{6}{\milli\meter}, and even the best methods, the iPhone LiDAR included, find only about half of the hazards in the TLS reference (recall 51--53\%).

\section{Limitations}
The benchmark has no ground-truth camera poses, so pose error is studied only indirectly. It covers twelve sites in one city, captured with one phone model, and includes no comparison with handheld LiDAR scanners. The main result requires a phone with a LiDAR to supply scale. The traversal study uses one robot and two policies, so its success rates describe this platform only.

\section*{Acknowledgment}
We thank Coco Robotics for generously providing the delivery robot used in our experiments, Junhua Huang for the wheelchair operation and demonstration, and Michael Schneider (Streets For All), Vu Tran (City of Irvine) and Zhoufei Zhu for inspiring the initial concept of this research.

\clearpage   %
\flushbottom
\color{black}   %

\makeatletter
\setlength{\@dblfptop}{0pt plus 1fil}\setlength{\@dblfpsep}{8pt}\setlength{\@dblfpbot}{0pt plus 1fil}   %
\makeatother
\clearpage

\begin{table*}[p]
\centering
\tiny
\setlength{\tabcolsep}{2.2pt}
\renewcommand{\arraystretch}{1.12}
{\normalsize\textsc{Appendix}\par}\vspace{10pt}

{\small\parbox{\textwidth}{\leadin{Overview.} This appendix supplements the main paper with complete per-spot quantitative breakdowns, implementation details, and extended qualitative comparisons across all twelve sites. Section~A reports per-frame depth errors and single-frame point-cloud visualizations (Tables~\ref{tab:perframe_all}--\ref{tab:perframe_all_scaled}, Fig.~\ref{fig:perframe_site1}); Section~B details per-spot surface reconstructions, pose-versus-scale variants, and qualitative hazard maps (Tables~\ref{tab:perspot_all}--\ref{tab:ladder}, Figs.~\ref{fig:perspotraw_3_1}--\ref{fig:perspotpf_3_1}); Section~C documents model checkpoints, protocol parameters, and the dataset (Tables~\ref{tab:checkpoints}--\ref{tab:sites}, Figs.~\ref{fig:mask_examples}--\ref{fig:spotviews_b}); and Section~D presents the simulation and real-world street trials (Figs.~\ref{fig:sim_4_1}--\ref{fig:street_spots}).}}\par\vspace{6pt}
{\small\parbox{\textwidth}{\leadin{Table conventions.} In the tables with one column per spot (Tables~\ref{tab:perframe_all}--\ref{tab:perframe_all_scaled} and~\ref{tab:perspot_all}--\ref{tab:perspot_scale}), columns are site--spot, Avg.\ is the mean over spots, Rank the mean rank over spots, and bold marks the best value in each column. * no metric scale; ** claims metric scale; $\dagger$: the same depth fused at the model's own camera poses instead of the ARKit poses, shown as reference and not ranked or bolded. Cells are colored on one absolute five-step scale, green to red, shared by every table; blocks without color are context.\newline AbsRel$\times$100: $<$1 / 1--2 / 2--5 / 5--10 / $>$10.\newline RMSE (mm): $<$6 / 6--13 / 13--25 / 25--51 / $>$51 (the \S303 tier cuts).\newline HI: $>$0.9 / 0.7--0.9 / 0.5--0.7 / 0.3--0.5 / $<$0.3.\newline Scale factor: off by $\le$10\% / 10--25\% / 25--50\% / 1.5--2$\times$ / $>$2$\times$ (either way).\newline Scale spread $\sigma_{\ln s}$: $<$0.02 / 0.02--0.05 / 0.05--0.10 / 0.10--0.20 / $>$0.20.}}\par\vspace{6pt}
{\small\parbox{\textwidth}{\leadin{A. Per-frame reconstruction.} Tables~\ref{tab:perframe_all} and~\ref{tab:perframe_all_scaled} report whole-frame and masked depth errors at all 17 spots before and after per-frame iPhone LiDAR scaling, and Fig.~\ref{fig:perframe_site1} shows the raw single-frame point clouds of every method at site~1. Without scaling, the models that claim metric depth vary widely from spot to spot and place the scene systematically too far or too near; scaled per frame, all models fall within 3.6--7.6\% whole-frame AbsRel.}}

\par\vspace{10pt}

\renewcommand{\thetable}{A.1}\caption{Details of per-frame study results. Raw output, no scaling.}
\label{tab:perframe_all}
\begin{adjustbox}{width=\linewidth, max totalheight=0.66\textheight}
\begin{tabular}{l|ccccccccccccccccc|cc}
\toprule
Method & 1--1 & 2--1 & 3--1 & 3--2 & 4--1 & 5--1 & 5--2 & 6--1 & 7--1 & 8--1 & 8--2 & 9--1 & 9--2 & 10--1 & 10--2 & 11--1 & 12--1 & Avg. & Rank \\
\midrule
\multicolumn{20}{c}{\cellcolor[RGB]{230,230,230}\textbf{AbsRel ($\times$100), whole frame, TLS pixels $\le$ 3\,m, raw}} \\
\midrule
iPhone LiDAR & \cellcolor[RGB]{226,241,205}\textbf{1.5} & \cellcolor[RGB]{226,241,205}\textbf{1.7} & \cellcolor[RGB]{255,245,200}\textbf{2.5} & \cellcolor[RGB]{226,241,205}\textbf{1.9} & \cellcolor[RGB]{255,245,200}\textbf{2.5} & \cellcolor[RGB]{226,241,205}\textbf{1.7} & \cellcolor[RGB]{255,245,200}\textbf{2.1} & \cellcolor[RGB]{255,245,200}\textbf{2.1} & \cellcolor[RGB]{226,241,205}\textbf{1.5} & \cellcolor[RGB]{226,241,205}\textbf{1.2} & \cellcolor[RGB]{255,245,200}\textbf{2.4} & \cellcolor[RGB]{226,241,205}\textbf{1.6} & \cellcolor[RGB]{226,241,205}\textbf{1.2} & \cellcolor[RGB]{198,232,207}\textbf{0.9} & \cellcolor[RGB]{226,241,205}\textbf{2.0} & \cellcolor[RGB]{255,245,200}\textbf{2.2} & \cellcolor[RGB]{226,241,205}\textbf{1.2} & \cellcolor[RGB]{226,241,205}\textbf{1.8} & \textbf{1.0} \\
Prompt Depth Anything & \cellcolor[RGB]{255,245,200}4.0 & \cellcolor[RGB]{255,245,200}4.3 & \cellcolor[RGB]{253,219,186}9.2 & \cellcolor[RGB]{253,219,186}8.8 & \cellcolor[RGB]{253,219,186}5.4 & \cellcolor[RGB]{255,245,200}3.2 & \cellcolor[RGB]{255,245,200}3.2 & \cellcolor[RGB]{253,219,186}5.0 & \cellcolor[RGB]{255,245,200}3.7 & \cellcolor[RGB]{255,245,200}3.5 & \cellcolor[RGB]{253,219,186}5.5 & \cellcolor[RGB]{255,245,200}4.0 & \cellcolor[RGB]{255,245,200}2.5 & \cellcolor[RGB]{255,245,200}4.3 & \cellcolor[RGB]{255,245,200}4.0 & \cellcolor[RGB]{255,245,200}5.0 & \cellcolor[RGB]{255,245,200}2.9 & \cellcolor[RGB]{255,245,200}4.6 & 2.0 \\
\bottomrule
\end{tabular}
\end{adjustbox}
\end{table*}

\begin{table*}[p]
\centering
\addtocounter{table}{-1}
\tiny
\setlength{\tabcolsep}{2.2pt}
\renewcommand{\arraystretch}{1.12}
\renewcommand{\thetable}{A.2}\caption{Details of per-frame study results. Each model scaled to the frame's own iPhone LiDAR.}
\label{tab:perframe_all_scaled}
\begin{adjustbox}{width=\linewidth, max totalheight=0.82\textheight}
\begin{tabular}{l|ccccccccccccccccc|cc}
\toprule
Method & 1--1 & 2--1 & 3--1 & 3--2 & 4--1 & 5--1 & 5--2 & 6--1 & 7--1 & 8--1 & 8--2 & 9--1 & 9--2 & 10--1 & 10--2 & 11--1 & 12--1 & Avg. & Rank \\
\midrule
\multicolumn{20}{c}{\cellcolor[RGB]{230,230,230}\textbf{AbsRel ($\times$100), whole frame, TLS pixels $\le$ 3\,m, scaled to the iPhone LiDAR}} \\
\midrule
iPhone LiDAR & \cellcolor[RGB]{226,241,205}\textbf{1.5} & \cellcolor[RGB]{226,241,205}\textbf{1.7} & \cellcolor[RGB]{255,245,200}\textbf{2.5} & \cellcolor[RGB]{226,241,205}\textbf{1.9} & \cellcolor[RGB]{255,245,200}\textbf{2.5} & \cellcolor[RGB]{226,241,205}\textbf{1.7} & \cellcolor[RGB]{255,245,200}\textbf{2.1} & \cellcolor[RGB]{255,245,200}\textbf{2.1} & \cellcolor[RGB]{226,241,205}\textbf{1.5} & \cellcolor[RGB]{226,241,205}\textbf{1.2} & \cellcolor[RGB]{255,245,200}\textbf{2.4} & \cellcolor[RGB]{226,241,205}\textbf{1.6} & \cellcolor[RGB]{226,241,205}\textbf{1.2} & \cellcolor[RGB]{198,232,207}\textbf{0.9} & \cellcolor[RGB]{226,241,205}\textbf{2.0} & \cellcolor[RGB]{255,245,200}\textbf{2.2} & \cellcolor[RGB]{226,241,205}\textbf{1.2} & \cellcolor[RGB]{226,241,205}\textbf{1.8} & \textbf{1.0} \\
Prompt Depth Anything & \cellcolor[RGB]{255,245,200}2.8 & \cellcolor[RGB]{255,245,200}3.5 & \cellcolor[RGB]{253,219,186}8.0 & \cellcolor[RGB]{253,219,186}7.5 & \cellcolor[RGB]{253,219,186}5.1 & \cellcolor[RGB]{255,245,200}2.4 & \cellcolor[RGB]{255,245,200}2.5 & \cellcolor[RGB]{255,245,200}4.1 & \cellcolor[RGB]{255,245,200}2.2 & \cellcolor[RGB]{255,245,200}2.3 & \cellcolor[RGB]{255,245,200}4.9 & \cellcolor[RGB]{255,245,200}2.7 & \cellcolor[RGB]{226,241,205}1.6 & \cellcolor[RGB]{255,245,200}3.2 & \cellcolor[RGB]{255,245,200}3.1 & \cellcolor[RGB]{255,245,200}3.8 & \cellcolor[RGB]{226,241,205}1.9 & \cellcolor[RGB]{255,245,200}3.6 & 4.5 \\
\bottomrule
\end{tabular}
\end{adjustbox}
\end{table*}

\begin{figure*}[p]
  \centering
  \includegraphics[width=0.92\textwidth]{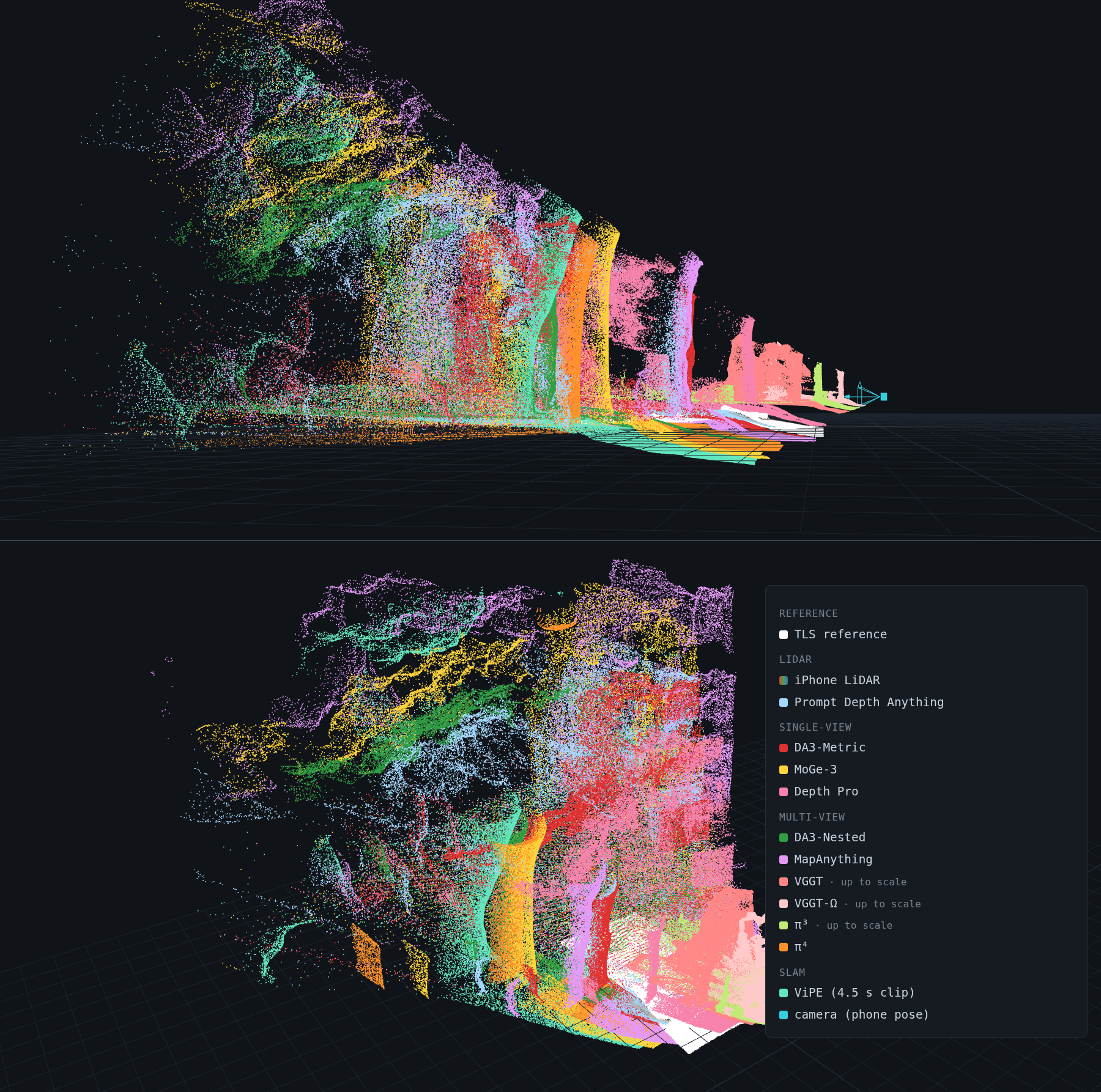}
  \renewcommand{\thefigure}{A.1}\caption{\textbf{Qualitative results of raw model outputs.} From one iPhone RGB frame at site 1. Top: side view, bottom: axonometric view. $\pi^4$ was run only on the full walk video, so it is shown from the adjacent video frame (1/30\,s later).}
  \label{fig:perframe_site1}
\end{figure*}

\clearpage

\begin{table*}[p]
\centering
\tiny
\setlength{\tabcolsep}{2.2pt}
\renewcommand{\arraystretch}{1.12}
{\small\parbox{\textwidth}{\leadin{B. Per-spot reconstruction and variants.} Tables~\ref{tab:perspot_all} and~\ref{tab:perspot_all_perframe} report whole-spot RMSE, masked RMSE, and HI at every spot for the raw and the LiDAR-scaled surfaces, and Figs.~\ref{fig:perspotraw_3_1} and~\ref{fig:perspotpf_3_1} show both at spot~3-1. Tables~\ref{tab:perspot_all_global}--\ref{tab:ladder} separate scale from pose: with one scale per spot (Table~\ref{tab:perspot_all_global}), the vision models' large per-frame scale spread ($\sigma_{\ln s} = 0.076$--$0.203$, vs.\ $0.005$ for Prompt Depth Anything; Table~\ref{tab:perspot_scale}) drops mean HI across the seven pose-estimating models from $0.32$ to $0.26$ (Table~\ref{tab:ladder}). Fusing at the models' own poses instead of ARKit's lowers it further, to $0.21$, and costs the leading models ($\pi^4$, VGGT-$\Omega$, and $\pi^3$) $0.16$--$0.20$ HI.}}\par\vspace{8pt}
\renewcommand{\thetable}{B.1}\caption{Details of per-spot study results. Raw. Metric models as they come; VGGT, VGGT-$\Omega$ and $\pi^3$ (*) have no metric scale and are not shown.}
\label{tab:perspot_all}
\begin{adjustbox}{width=\linewidth, max totalheight=0.72\textheight}
\begin{tabular}{l|ccccccccccccccccc|cc}
\toprule
Method & 1--1 & 2--1 & 3--1 & 3--2 & 4--1 & 5--1 & 5--2 & 6--1 & 7--1 & 8--1 & 8--2 & 9--1 & 9--2 & 10--1 & 10--2 & 11--1 & 12--1 & Avg. & Rank \\
\midrule
\multicolumn{20}{c}{\cellcolor[RGB]{230,230,230}\textbf{RMSE (mm): elevation difference to TLS on the corridor}} \\
\midrule
iPhone LiDAR & \cellcolor[RGB]{226,241,205}\textbf{11.2} & \cellcolor[RGB]{226,241,205}\textbf{6.5} & \cellcolor[RGB]{255,245,200}\textbf{13.2} & \cellcolor[RGB]{226,241,205}\textbf{6.7} & \cellcolor[RGB]{255,245,200}\textbf{18.2} & \cellcolor[RGB]{226,241,205}\textbf{9.1} & \cellcolor[RGB]{226,241,205}\textbf{7.5} & \cellcolor[RGB]{226,241,205}\textbf{12.7} & \cellcolor[RGB]{226,241,205}\textbf{8.0} & \cellcolor[RGB]{226,241,205}\textbf{12.6} & \cellcolor[RGB]{255,245,200}\textbf{16.5} & \cellcolor[RGB]{255,245,200}\textbf{13.3} & \cellcolor[RGB]{226,241,205}\textbf{10.7} & \cellcolor[RGB]{198,232,207}\textbf{5.7} & \cellcolor[RGB]{198,232,207}\textbf{4.1} & \cellcolor[RGB]{226,241,205}\textbf{6.4} & \cellcolor[RGB]{226,241,205}\textbf{7.6} & \cellcolor[RGB]{226,241,205}\textbf{10.0} & \textbf{1.0} \\
Prompt Depth Anything & \cellcolor[RGB]{255,245,200}18.9 & \cellcolor[RGB]{226,241,205}12.7 & \cellcolor[RGB]{253,219,186}32.9 & \cellcolor[RGB]{255,245,200}21.7 & \cellcolor[RGB]{255,245,200}22.8 & \cellcolor[RGB]{226,241,205}10.8 & \cellcolor[RGB]{226,241,205}10.6 & \cellcolor[RGB]{253,219,186}29.7 & \cellcolor[RGB]{255,245,200}20.8 & \cellcolor[RGB]{255,245,200}17.0 & \cellcolor[RGB]{255,245,200}18.3 & \cellcolor[RGB]{255,245,200}21.8 & \cellcolor[RGB]{255,245,200}21.3 & \cellcolor[RGB]{255,245,200}14.2 & \cellcolor[RGB]{226,241,205}9.8 & \cellcolor[RGB]{255,245,200}17.0 & \cellcolor[RGB]{255,245,200}16.1 & \cellcolor[RGB]{255,245,200}18.6 & 2.0 \\
\bottomrule
\end{tabular}
\end{adjustbox}
\end{table*}

\begin{table*}[p]
\centering
\addtocounter{table}{-1}
\tiny
\setlength{\tabcolsep}{2.2pt}
\renewcommand{\arraystretch}{1.12}
\renewcommand{\thetable}{B.2}\caption{Details of per-spot study results. One scale per frame from the iPhone LiDAR.}
\label{tab:perspot_all_perframe}
\begin{adjustbox}{width=\linewidth, max totalheight=0.82\textheight}
\begin{tabular}{l|ccccccccccccccccc|cc}
\toprule
Method & 1--1 & 2--1 & 3--1 & 3--2 & 4--1 & 5--1 & 5--2 & 6--1 & 7--1 & 8--1 & 8--2 & 9--1 & 9--2 & 10--1 & 10--2 & 11--1 & 12--1 & Avg. & Rank \\
\midrule
\multicolumn{20}{c}{\cellcolor[RGB]{230,230,230}\textbf{RMSE (mm): elevation difference to TLS on the corridor}} \\
\midrule
iPhone LiDAR & \cellcolor[RGB]{226,241,205}\textbf{11.2} & \cellcolor[RGB]{226,241,205}\textbf{6.5} & \cellcolor[RGB]{255,245,200}\textbf{13.2} & \cellcolor[RGB]{226,241,205}\textbf{6.7} & \cellcolor[RGB]{255,245,200}18.2 & \cellcolor[RGB]{226,241,205}\textbf{9.1} & \cellcolor[RGB]{226,241,205}\textbf{7.5} & \cellcolor[RGB]{226,241,205}12.7 & \cellcolor[RGB]{226,241,205}8.0 & \cellcolor[RGB]{226,241,205}12.6 & \cellcolor[RGB]{255,245,200}\textbf{16.5} & \cellcolor[RGB]{255,245,200}\textbf{13.3} & \cellcolor[RGB]{226,241,205}\textbf{10.7} & \cellcolor[RGB]{198,232,207}5.7 & \cellcolor[RGB]{198,232,207}\textbf{4.1} & \cellcolor[RGB]{226,241,205}\textbf{6.4} & \cellcolor[RGB]{226,241,205}7.6 & \cellcolor[RGB]{226,241,205}\textbf{10.0} & \textbf{1.8} \\
Prompt Depth Anything & \cellcolor[RGB]{226,241,205}11.7 & \cellcolor[RGB]{226,241,205}7.6 & \cellcolor[RGB]{255,245,200}24.4 & \cellcolor[RGB]{226,241,205}10.5 & \cellcolor[RGB]{255,245,200}20.4 & \cellcolor[RGB]{226,241,205}9.5 & \cellcolor[RGB]{226,241,205}8.3 & \cellcolor[RGB]{255,245,200}23.6 & \cellcolor[RGB]{255,245,200}16.1 & \cellcolor[RGB]{255,245,200}14.9 & \cellcolor[RGB]{255,245,200}17.0 & \cellcolor[RGB]{255,245,200}16.3 & \cellcolor[RGB]{255,245,200}16.5 & \cellcolor[RGB]{226,241,205}6.9 & \cellcolor[RGB]{198,232,207}5.0 & \cellcolor[RGB]{226,241,205}9.2 & \cellcolor[RGB]{226,241,205}8.1 & \cellcolor[RGB]{255,245,200}13.3 & 4.6 \\
\bottomrule
\end{tabular}
\end{adjustbox}
\end{table*}

\begin{table*}[p]
\centering
\addtocounter{table}{-2}   %
\tiny
\setlength{\tabcolsep}{2.2pt}
\renewcommand{\arraystretch}{1.12}
\renewcommand{\thetable}{B.3}\caption{Details of per-spot study results. One scale per spot. Each method's scale factor to TLS.}
\label{tab:perspot_all_global}
\addtocounter{table}{1}   %
\begin{adjustbox}{width=\linewidth, max totalheight=0.82\textheight}
\begin{tabular}{l|ccccccccccccccccc|cc}
\toprule
Method & 1--1 & 2--1 & 3--1 & 3--2 & 4--1 & 5--1 & 5--2 & 6--1 & 7--1 & 8--1 & 8--2 & 9--1 & 9--2 & 10--1 & 10--2 & 11--1 & 12--1 & Avg. & Rank \\
\midrule
\multicolumn{20}{c}{\cellcolor[RGB]{230,230,230}\textbf{RMSE (mm): elevation difference to TLS on the corridor}} \\
\midrule
iPhone LiDAR & \cellcolor[RGB]{226,241,205}\textbf{11.2} & \cellcolor[RGB]{226,241,205}\textbf{6.5} & \cellcolor[RGB]{255,245,200}\textbf{13.2} & \cellcolor[RGB]{226,241,205}\textbf{6.7} & \cellcolor[RGB]{255,245,200}18.2 & \cellcolor[RGB]{226,241,205}\textbf{9.1} & \cellcolor[RGB]{226,241,205}\textbf{7.5} & \cellcolor[RGB]{226,241,205}\textbf{12.7} & \cellcolor[RGB]{226,241,205}8.0 & \cellcolor[RGB]{226,241,205}\textbf{12.6} & \cellcolor[RGB]{255,245,200}\textbf{16.5} & \cellcolor[RGB]{255,245,200}\textbf{13.3} & \cellcolor[RGB]{226,241,205}\textbf{10.7} & \cellcolor[RGB]{198,232,207}5.7 & \cellcolor[RGB]{198,232,207}\textbf{4.1} & \cellcolor[RGB]{226,241,205}\textbf{6.4} & \cellcolor[RGB]{226,241,205}\textbf{7.6} & \cellcolor[RGB]{226,241,205}\textbf{10.0} & \textbf{1.2} \\
Prompt Depth Anything & \cellcolor[RGB]{226,241,205}11.4 & \cellcolor[RGB]{226,241,205}7.5 & \cellcolor[RGB]{253,219,186}25.3 & \cellcolor[RGB]{226,241,205}11.6 & \cellcolor[RGB]{255,245,200}20.8 & \cellcolor[RGB]{226,241,205}9.2 & \cellcolor[RGB]{226,241,205}8.0 & \cellcolor[RGB]{255,245,200}21.2 & \cellcolor[RGB]{255,245,200}14.8 & \cellcolor[RGB]{255,245,200}14.9 & \cellcolor[RGB]{255,245,200}16.9 & \cellcolor[RGB]{255,245,200}15.7 & \cellcolor[RGB]{255,245,200}15.8 & \cellcolor[RGB]{226,241,205}6.3 & \cellcolor[RGB]{198,232,207}5.7 & \cellcolor[RGB]{226,241,205}9.7 & \cellcolor[RGB]{226,241,205}8.3 & \cellcolor[RGB]{255,245,200}13.1 & 2.9 \\
\bottomrule
\end{tabular}
\end{adjustbox}
\end{table*}

\begin{table*}[p]
\centering
\addtocounter{table}{-1}
\tiny
\setlength{\tabcolsep}{2.2pt}
\renewcommand{\arraystretch}{1.12}
\renewcommand{\thetable}{B.4}\caption{Details of per-spot study results. One scale per frame from the iPhone LiDAR. Each method's scale factor to TLS and their scale spread within the spot.}\label{tab:perspot_scale}
\begin{adjustbox}{width=\linewidth, max totalheight=0.82\textheight}
\begin{tabular}{l|ccccccccccccccccc|cc}
\toprule
Method & 1--1 & 2--1 & 3--1 & 3--2 & 4--1 & 5--1 & 5--2 & 6--1 & 7--1 & 8--1 & 8--2 & 9--1 & 9--2 & 10--1 & 10--2 & 11--1 & 12--1 & Avg. & Rank \\
\midrule
\multicolumn{20}{c}{\cellcolor[RGB]{230,230,230}\textbf{Scale factor to TLS, median over the site's frames (bold = closest to 1; -- = as measured; grey: * converts the model's own units, not an error, not coloured or ranked)}} \\
\midrule
iPhone LiDAR & -- & -- & -- & -- & -- & -- & -- & -- & -- & -- & -- & -- & -- & -- & -- & -- & -- & -- & -- \\
Prompt Depth Anything & \cellcolor[RGB]{198,232,207}\textbf{0.97} & \cellcolor[RGB]{198,232,207}\textbf{0.98} & \cellcolor[RGB]{198,232,207}\textbf{0.98} & \cellcolor[RGB]{198,232,207}\textbf{0.98} & \cellcolor[RGB]{198,232,207}\textbf{0.99} & \cellcolor[RGB]{198,232,207}\textbf{0.98} & \cellcolor[RGB]{198,232,207}\textbf{0.98} & \cellcolor[RGB]{198,232,207}\textbf{0.98} & \cellcolor[RGB]{198,232,207}\textbf{0.98} & \cellcolor[RGB]{198,232,207}\textbf{0.98} & \cellcolor[RGB]{198,232,207}\textbf{0.98} & \cellcolor[RGB]{198,232,207}\textbf{0.98} & \cellcolor[RGB]{198,232,207}\textbf{0.98} & \cellcolor[RGB]{198,232,207}\textbf{0.98} & \cellcolor[RGB]{198,232,207}\textbf{0.98} & \cellcolor[RGB]{198,232,207}\textbf{0.98} & \cellcolor[RGB]{198,232,207}\textbf{0.98} & \cellcolor[RGB]{198,232,207}\textbf{0.98} & \textbf{1.0} \\
\bottomrule
\end{tabular}
\end{adjustbox}
\vspace{14pt}
{\footnotesize\setlength{\tabcolsep}{6pt}\renewcommand{\arraystretch}{1.1}
\renewcommand{\thetable}{B.5}\caption{Summaries of per-spot study results. Scale and pose, one change at a time, for the seven models that estimate their own poses. \textit{Start}: each frame scaled to its iPhone LiDAR, fused at the ARKit poses (Table~\ref{tab:main_perspot}). \textit{Own poses}: the same per-frame scale, fused at the model's own poses. \textit{One scale per spot}: the model's chunks joined as in Table~\ref{tab:perspot_all_global}, one scale for the whole spot, fused at the ARKit poses. HI: Hazard Index. $\Delta$: change from \textit{Start}.}
\label{tab:ladder}
\begin{tabular}{l|c|cc|cc}
\toprule
 & & \multicolumn{2}{c|}{Own poses} & \multicolumn{2}{c}{One scale per spot} \\
 & Start & \multicolumn{2}{c|}{per-frame scale} & \multicolumn{2}{c}{ARKit poses} \\
Model & HI & HI & $\Delta$ & HI & $\Delta$ \\
\midrule
$\pi^4$ & 0.40 & 0.20 & $-$0.20 & 0.33 & $-$0.08 \\
VGGT-$\Omega$ & 0.40 & 0.24 & $-$0.16 & 0.31 & $-$0.09 \\
$\pi^3$ & 0.39 & 0.21 & $-$0.18 & 0.31 & $-$0.08 \\
VGGT & 0.27 & 0.20 & $-$0.07 & 0.24 & $-$0.03 \\
DA3-Nested & 0.28 & 0.21 & $-$0.07 & 0.23 & $-$0.05 \\
MapAnything & 0.29 & 0.19 & $-$0.10 & 0.23 & $-$0.06 \\
ViPE & 0.18 & 0.22 & +0.04 & 0.17 & $-$0.01 \\
\midrule
Mean of seven & 0.32 & 0.21 & $-$0.11 & 0.26 & $-$0.06 \\
\bottomrule
\end{tabular}}
\end{table*}

\begin{figure*}[p]
  \centering
  \includegraphics[width=\textwidth,height=0.9\textheight,keepaspectratio]{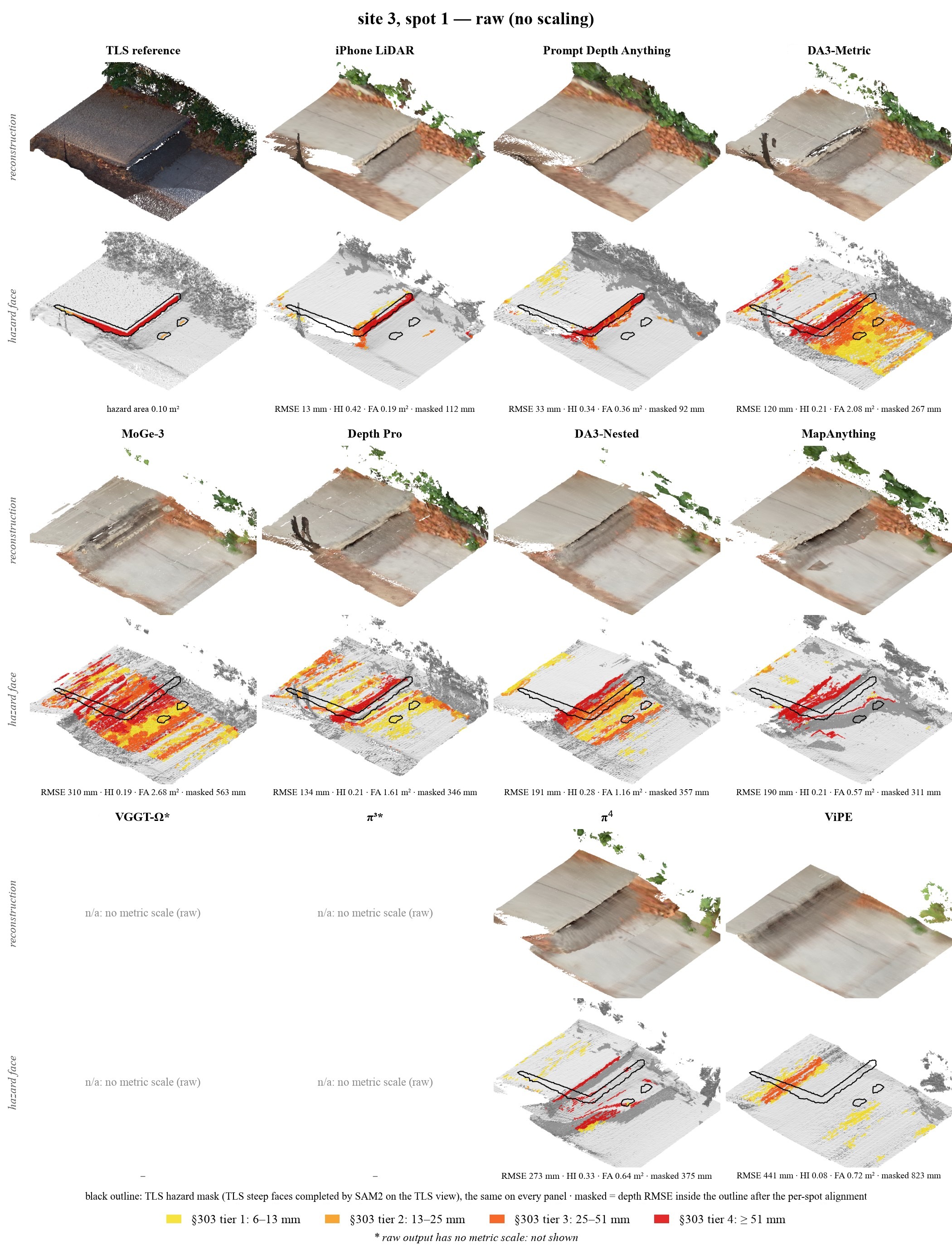}
  \renewcommand{\thefigure}{B.1}\caption{\textbf{Qualitative results of per-spot study.} Spot 3-1. Raw model output fused with the ARKit poses, VGGT-$\Omega$ and $\pi^3$ (*) have no metric scale. Each method includes its reconstruction in its own color, and its hazard faces over the shaded surface, with TLS hazard mask outlined in black. VGGT, superseded by VGGT-$\Omega$, is in the tables only.}
  \label{fig:perspotraw_3_1}
\end{figure*}

\begin{figure*}[p]
  \centering
  \includegraphics[width=\textwidth,height=0.9\textheight,keepaspectratio]{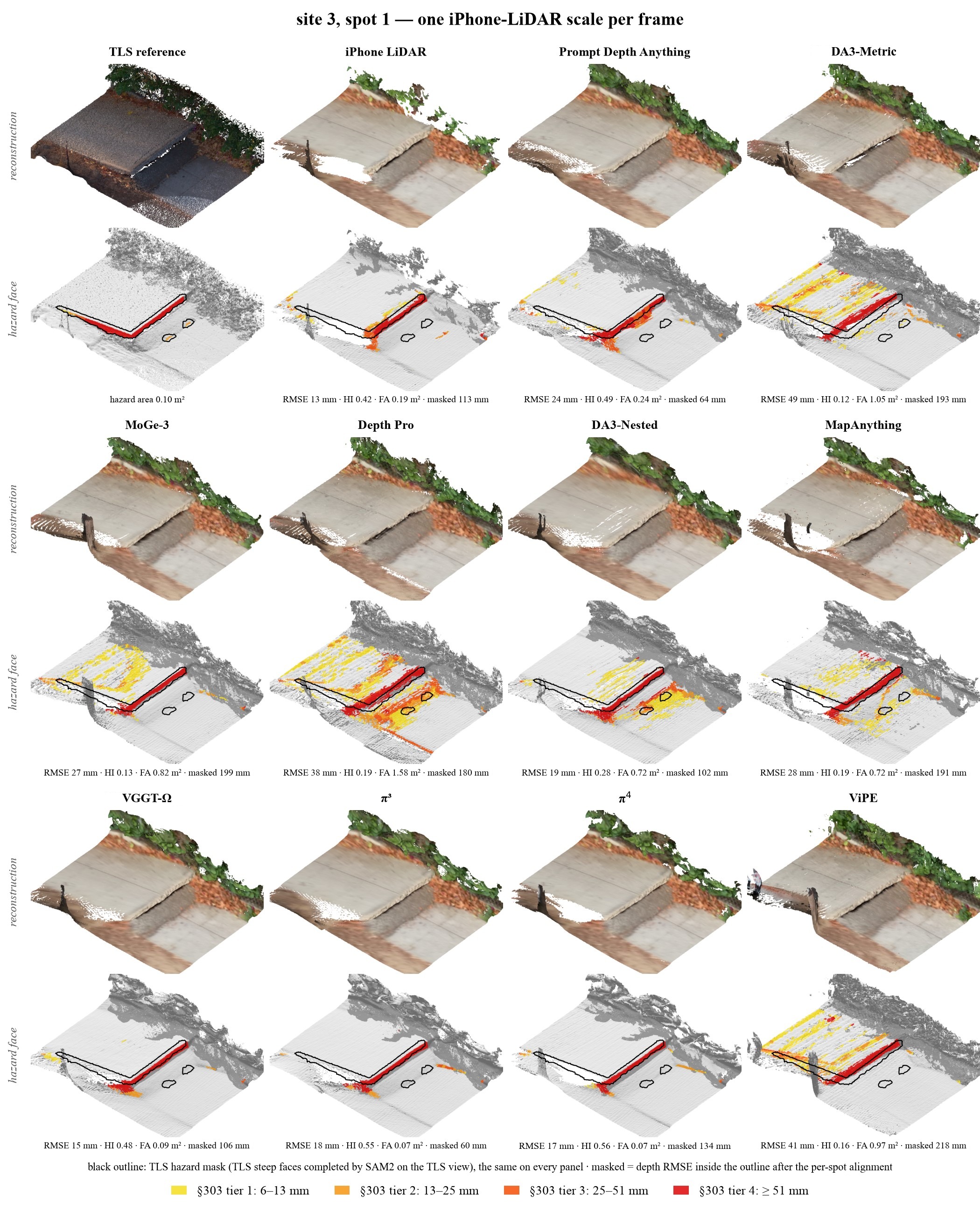}
  \renewcommand{\thefigure}{B.2}\caption{\textbf{Qualitative results of per-spot study.} Spot 3-1. Every method scaled per frame to the frame's own iPhone LiDAR (one median ratio) and fused at the ARKit poses; the iPhone LiDAR is used as measured. Each method includes its reconstruction in its own color, and its hazard faces over the shaded surface, with TLS hazard mask outlined in black. VGGT, superseded by VGGT-$\Omega$, is in the tables only.}
  \label{fig:perspotpf_3_1}
\end{figure*}

\clearpage

\begin{figure*}[p]
  \centering
  {\small\parbox{\textwidth}{\leadin{C. Methods, protocol parameters, and dataset.} Table~\ref{tab:checkpoints} lists each method's checkpoint and input resolution, and the protocol details and parameters (hazard faces, TLS reference, per-frame and per-spot protocols, simulation, embodiment) are given with Fig.~\ref{fig:sitemap}. Fig.~\ref{fig:mask_examples} shows hazard masks on the TLS scans, and Fig.~\ref{fig:sitemap}, Table~\ref{tab:sites}, and Figs.~\ref{fig:dataset}--\ref{fig:spotviews_b} document the site locations, site attributes, and TLS views of all 17 spots.}}
  \par\vspace{14pt}
  \renewcommand{\thetable}{C.1}\captionof{table}{Checkpoints and input resolution (width$\times$height) of the twelve methods.}
  \label{tab:checkpoints}
  {\footnotesize\setlength{\tabcolsep}{6pt}\renewcommand{\arraystretch}{1.08}
  \begin{tabular}{lll}
  \toprule
  Method & Checkpoint & Input \\
  \midrule
  iPhone LiDAR & sensor depth, confidence 2 & $256\times192$ \\
  Prompt Depth Anything & prompt-depth-anything-vitl & $1008\times756$ + LiDAR $256\times192$ \\
  DA3-Metric & DA3METRIC-LARGE & $504\times378$ \\
  MoGe-3 & moge-3-vitg & $1920\times1440$ (resized by the model) \\
  Depth Pro & apple/DepthPro (depth\_pro.pt) & $1920\times1440$ (resized by the model) \\
  DA3-Nested & DA3NESTED-GIANT-LARGE-1.1 & $504\times378$ \\
  MapAnything & facebook/map-anything (CC-BY-NC, rev.\ a1d87e9) & $518\times392$ \\
  VGGT & facebook/VGGT-1B & $518\times392$ \\
  VGGT-$\Omega$ & vggt\_omega\_1b\_512 & $592\times448$ \\
  $\pi^3$ & yyfz233/Pi3 (original, not Pi3X) & $574\times434$ \\
  $\pi^4$ & yyfz233/Pi4 (code 32dfbea) & $512\times384$ \\
  ViPE & NVIDIA ViPE 1.2.0, default pipeline & $640\times480$ \\
  \bottomrule
  \end{tabular}}
  \par\vspace{14pt}
  \includegraphics[width=\textwidth,height=0.5\textheight,keepaspectratio]{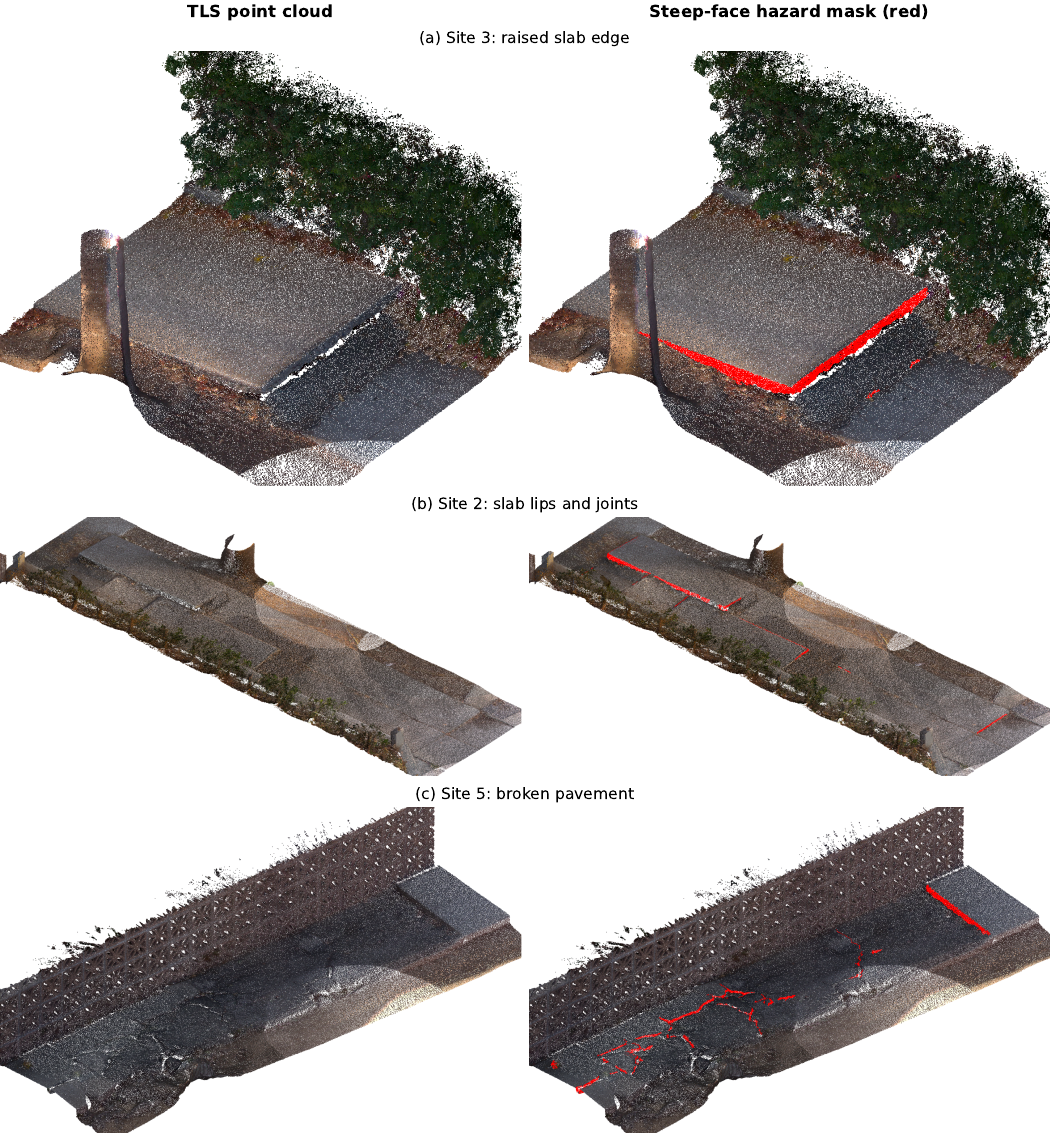}
  \renewcommand{\thefigure}{C.1}\captionof{figure}{\textbf{Hazard masks.} Left: TLS scans. Right: hazard mask.}
  \label{fig:mask_examples}
\end{figure*}

\begin{figure*}[p]
  \vspace*{4pt}
  \centering
  \parbox{\textwidth}{\small\leadin{Protocol details and parameters.}\newline\textit{Hazard faces:} points steeper than 1:2 whose elevation spread within \SI{25}{\milli\meter} is at least \SI{6}{\milli\meter}, clustered at \SI{12}{\milli\meter}; faces taller than \SI{0.3}{\meter} (objects), shorter than \SI{5}{\centi\meter}, or green (vegetation) are dropped; faces within \SI{5}{\centi\meter} are linked into edges, kept if at least \SI{10}{\centi\meter} long. At site~9 only, method hazard cells spanning more than \SI{0.35}{\meter} in height are dropped as building walls.\newline\textit{TLS reference:} five sites were refined by cloud-to-cloud optimization, with bundle errors of 4--\SI{14}{\milli\meter}; holes cover at most 0.6\% of the evaluated area at ten sites, 1.5\% at site~12, and 7\% at site~10.\newline\leadin{Per-frame protocol.} Starting from the frame's ARKit pose under the spot's alignment (Sec.~\ref{sec:protocol}), we refine the pose by rigid ICP (rotation and translation, no scale) on the frame's own LiDAR depth, with points within \SI{0.25}{\meter} of the hazard excluded; the reference is ray-cast from the fitted pose. For each spot we divide the camera-to-hazard distance into four \SI{0.5}{\meter} bins between 1 and \SI{3}{\meter}. In each bin we take the frame closest to the bin centre whose fitted render shows at least 1{,}000 TLS hazard pixels and whose pose fit passes (ICP fitness at least 0.85, median TLS-minus-LiDAR depth difference within \SI{10}{\milli\meter}, correction at most \SI{0.3}{\meter} and \ang{5}); otherwise the next closest.\newline\leadin{Per-spot protocol.} The multi-view models run in chunks of 60 frames (DA3-Nested 30) overlapping by 10; ViPE runs once over the whole recording. Depth maps are fused into one surface per site using Open3D's TSDF volume integration~\cite{curless1996,zhou2018open3d} with \SI{8}{\milli\meter} voxels, \SI{40}{\milli\meter} truncation, and depth up to \SI{2.5}{\meter}. All surfaces are evaluated on the same \SI{2}{\centi\meter} grid, with the same masks and the same alignment. In the own-pose variant, each model is placed by one similarity transform (Sim(3); rigid at the raw level) from its estimated camera path to the iPhone camera path, with no ICP.\newline\leadin{Simulation protocol.} Each trial starts with a small random offset in position (up to \SI{0.10}{\meter}) and heading (up to \ang{5}). A trial fails as stuck if the robot advances less than \SI{0.1}{\meter} along the route in \SI{10}{\second} (a time cap of $\max(\SI{60}{\second}, \SI{4}{\second\per\meter})$ also counts as stuck), or as off sidewalk if its centre leaves the sidewalk evaluation area by more than one robot width (\SI{0.61}{\meter}).\newline\leadin{Embodiment.} In simulation we use the SidewalkBench Coco robot asset~\cite{sidewalkbench}, with \SI{220}{\milli\meter} wheels, a \SI{0.456}{\meter} wheelbase, a \SI{0.472}{\meter} track, and a wheel effort limit of \SI{2.75}{\newton\meter} (the asset default). On the street we use a Coco robot~\cite{cocorobotics}, 0.76$\times$0.61$\times$\SI{0.71}{\meter} on \SI{220}{\milli\meter} wheels; its wheel torque is unknown. The wheelchair is a Permobil M3 Corpus~\cite{permobil-m3}, mid-wheel drive with 14~in (\SI{355}{\milli\meter}) drive wheels and 7~in casters, rated to climb \SI{50}{\milli\meter} obstacles (\SI{75}{\milli\meter} with a run-up).\newline Remaining parameters are in the released code.}
  \par\vspace{12pt}
  \includegraphics[width=\textwidth]{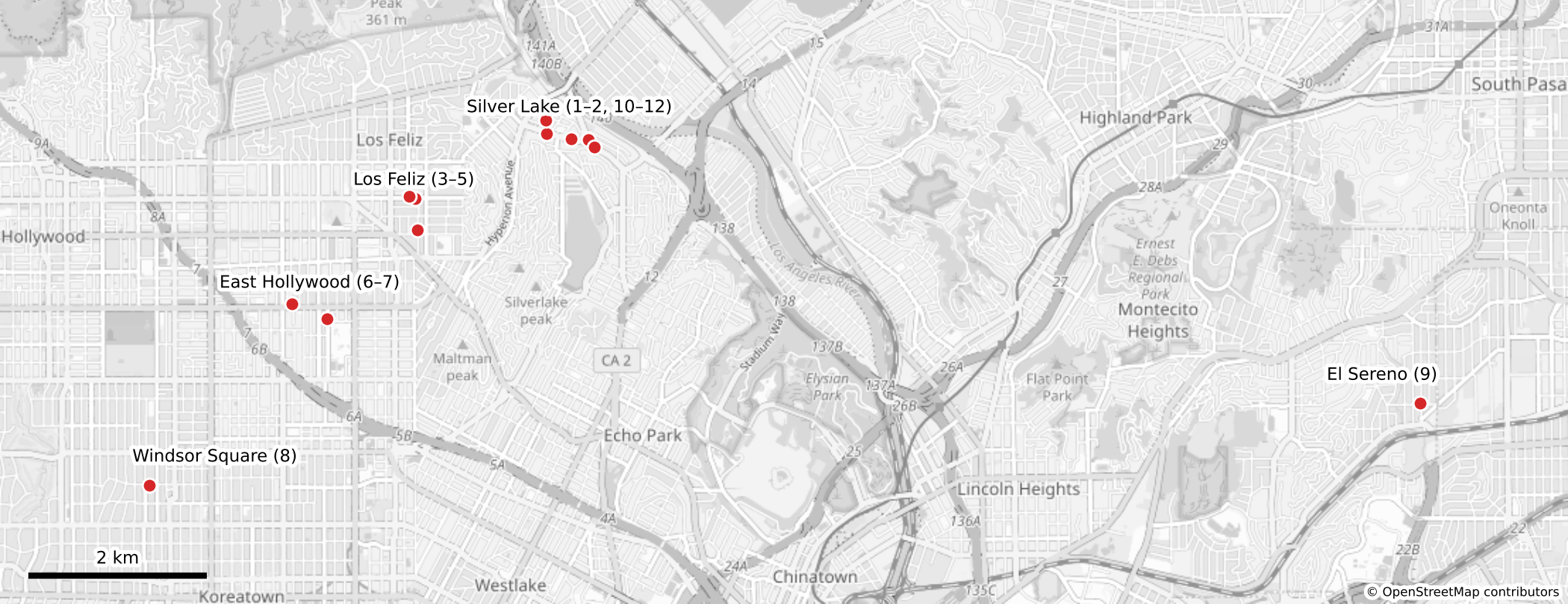}
  \renewcommand{\thefigure}{C.2}\caption{\textbf{Data map.} The twelve \dataset{} sites in Los Angeles. Numbered as in Table~\ref{tab:sites}, in five neighborhoods within a \SI{15}{\kilo\meter} span. Basemap \copyright{} OpenStreetMap contributors.}
  \label{fig:sitemap}
  \vspace{28pt}
  \makeatletter\def\@captype{table}\makeatother
\renewcommand{\thetable}{C.2}\caption{Site attributes. Frontage: R residential, C commercial, M mixed. Income: L lower ($\leq$80\% of area median income), M moderate (80--120\%), H above moderate ($>$120\%). Tract median household income (ACS 2019--2023)~\cite{acs} against the 2025 California HCD categories for Los Angeles County~\cite{hud2025}. Max step: largest step of hazard face at the site. Grade: median running slope of the walkway polygon. Len.: site length.}
\label{tab:sites}
\centering
\scriptsize
\setlength{\tabcolsep}{2.5pt}
\begin{tabular}{@{}rlccll@{\,}lrr@{}}
\toprule
Site & Neighborhood & Front. & Inc. & Defect & \multicolumn{2}{l}{Max step} & Grade & Len. \\
 & & & & & \multicolumn{2}{l}{(mm) (tier)} & (\%) & (m) \\
\midrule
1  & Silver Lake & M & M & lifted slab & 115 & (4) & 2.8 & 16 \\
2  & Silver Lake & C & H & lifted slab & 69 & (4) & 2.4 & 17 \\
3  & Los Feliz & R & M & ramp $\to$ drop, lip & 80 & (4) & 2.5 & 20 \\
4  & Los Feliz & R & M & lifted slab on grade & 76 & (4) & 8.4 & 19 \\
5  & Los Feliz & R & H & multiple lips & 68 & (4) & 3.0 & 20 \\
6  & East Hollywood & M & L & step on grade & 154 & (4) & 6.5 & 11 \\
7  & East Hollywood & M & L & minor lips & 25 & (3) & 3.8 & 11 \\
8  & Windsor Square & R & M & curb-like step, lips & 207 & (4) & 4.1 & 42 \\
9  & El Sereno & R & M & serial uplifts on grade & 158 & (4) & 8.3 & 50 \\
10 & Silver Lake & R & M & steep grade, minor lips & 27 & (3) & 12.5 & 37 \\
11 & Silver Lake & R & M & near-intact (mild) & 19 & (2) & 6.6 & 10 \\
12 & Silver Lake & R & M & single lip & 39 & (3) & 2.0 & 13 \\
\bottomrule
\end{tabular}
\end{figure*}

\clearpage

\begin{figure*}[p]
  \centering
  \includegraphics[width=\textwidth]{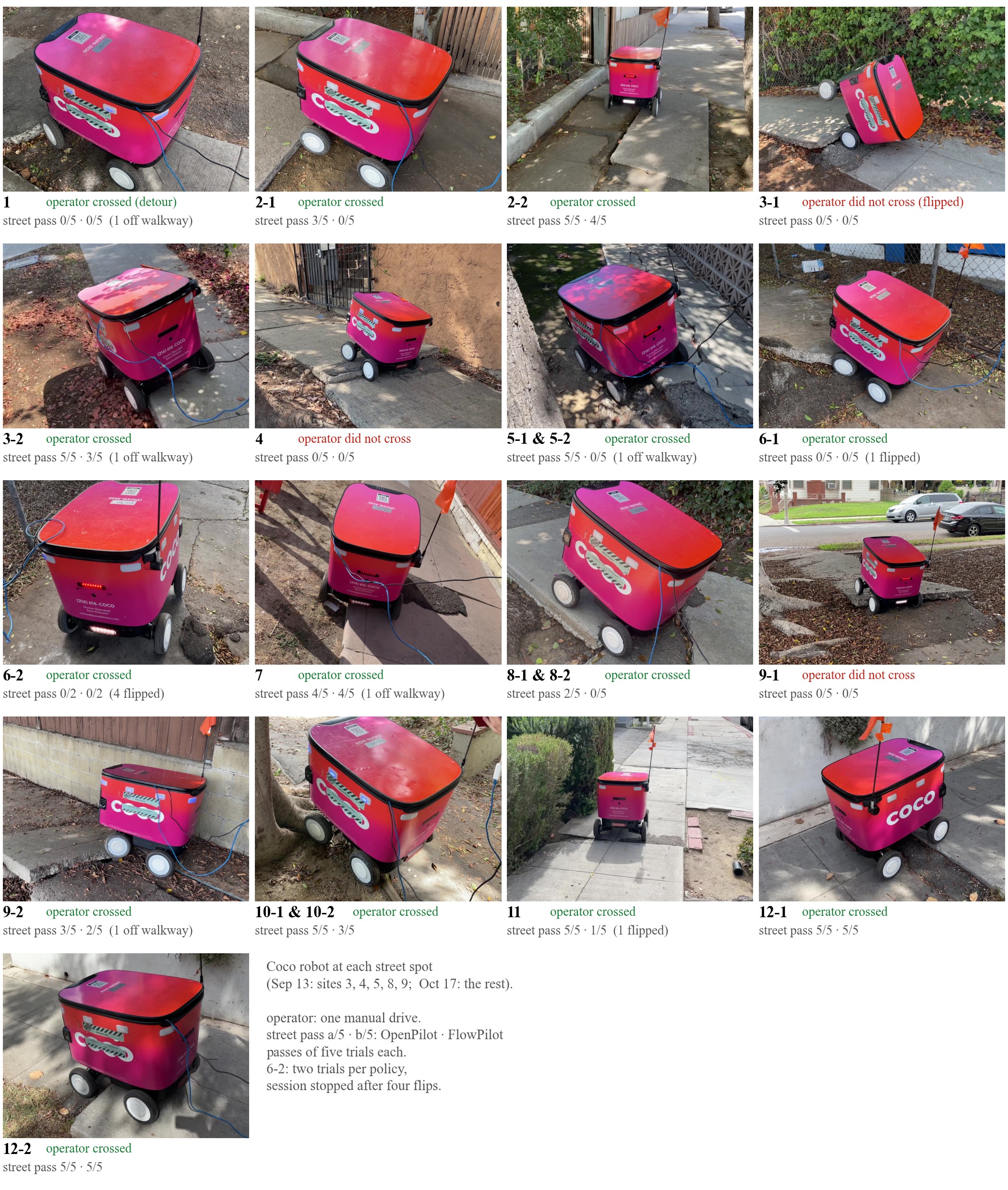}
  \renewcommand{\thefigure}{D.3}\caption{\textbf{Qualitative results of real-world experiments.} The Coco robot at 20 spot-directions (Sec.~\ref{sec:street}), one frame of the trial footage per spot. At sites 5, 8 and 10, one drive crosses both spots, so the 20 spot-directions are covered by 17 drives. Each drive has 1 manual trial, 5 OpenPilot trials and 5 FlowPilot trials. At 6-2 each policy ran two trials and all four ended with a flip.}
  \label{fig:street_spots}
\end{figure*}
\clearpage
\clearpage
\clearpage
\clearpage
\clearpage
\clearpage
\clearpage
\clearpage
\clearpage
\clearpage
\clearpage
\clearpage
\clearpage
\clearpage

\clearpage

\clearpage

\clearpage
\clearpage

\end{document}